\documentclass{article}

\PassOptionsToPackage{numbers, compress, sort}{natbib}

\usepackage[preprint]{neurips_2024}

\usepackage[utf8]{inputenc} 
\usepackage[T1]{fontenc}    
\usepackage{url}            
\usepackage{amssymb,amsfonts,amsmath,amsthm} 
\usepackage{enumerate,enumitem,graphicx,mathrsfs,eucal,verbatim, bbm, derivative}
\usepackage{tikz, tikz-cd,graphicx}
\usepackage{wasysym}
\usepackage{rotating}
\usepackage{hyperref}    
\usepackage{xcolor}
\hypersetup{
     colorlinks = true,
     linkcolor = blue,
     anchorcolor = blue,
     citecolor = red,
     filecolor = blue,
     urlcolor = blue
     }
\usepackage{graphicx}   
\usepackage{mathrsfs}
\usetikzlibrary{arrows}
\usetikzlibrary{arrows.meta}
\definecolor{figblue}{HTML}{0072B2}   
\definecolor{figred}{HTML}{D55E00}    
\definecolor{figpurple}{HTML}{AA4499} 
\definecolor{figgray}{HTML}{64748B}   
\tikzset{
  figstyle/.style={line cap=round, line join=round, >={Stealth[length=2.2mm, width=1.7mm]}},
  figplane/.style={fill=#1!15, draw=none},
  figline/.style={draw=#1, line width=1.5pt},
  figvector/.style={draw=#1, line width=2pt, ->},
  fighelper/.style={draw=figgray, line width=0.6pt, densely dotted},
  figarc/.style={draw=figgray!80!black, line width=0.6pt}
}
\usepackage[small]{caption}
\usepackage{placeins}
\usepackage{float}
\usepackage{subcaption} 
\usepackage{wrapfig}
\usepackage{pgfplots}
\pgfplotsset{compat=1.15}
\usepgfplotslibrary{groupplots}
\usepackage{epigraph}
\usepackage{footnotehyper}
\makesavenoteenv{table}
\makesavenoteenv{tabular}

\theoremstyle{plain}
\newtheorem{theorem}{Theorem}
\theoremstyle{definition}

\theoremstyle{remark}

\let\svthefootnote\thefootnote
\newcommand\freefootnote[1]{%
  \let\thefootnote\relax%
  \footnotetext{\hspace{-.5em}#1}%
  \let\thefootnote\svthefootnote%
}

\title{Are Feature Discovery Algorithms\\ Geometrically Biased?}

\author{%
Se Eun Choi *\\
University of Osnabr\"uck
 \And
Paul Breiding *\\
University of Osnabr\"uck
}

\begin{document}

\maketitle

\begin{abstract}
When feature discovery algorithms in mechanistic interpretability decompose neural activations, does the recovered geometry reflect the structure learned by the network or the geometric preferences of the algorithm? 
We study this question in synthetic configurations with known features, explore relevant feature discovery failures~\cite{Templeton2024,ChaninAbsorption2025,ChaninHedging2025,Leask2025,Bussmann2025}, and connect our findings to the condition number of join decompositions~\cite{BV2016} by Breiding-Vannieuwenhoven. 
Our experiments are guided by the geometry of that condition number.
Even when the decomposition with respect to the ground-truth features is unique, poorly conditioned feature arrangements can lead to feature splitting and merging, often resulting in smaller reported condition numbers. 
For a simplified linear encoder, we show that under certain assumptions, the reconstruction loss contains a condition-dependent term. This provides a possible mechanism for favoring well-conditioned arrangements.

Our results show that a well-conditioned recovered feature arrangement does not necessarily imply a well-conditioned underlying one. This calls into question whether learned dictionaries can be used as evidence for the geometry of neural representations. 
We further show that when features are considered as nonlinear manifolds, decompositions on these feature manifolds can be substantially better conditioned than those in their linear spans.
\end{abstract}


\section{Introduction}\label{sec:intro}
\freefootnote{*Equal contribution.}

Feature discovery algorithms from mechanistic interpretability provide a way to study the geometric structure of neural activations. Their learned feature dictionaries can be used to reconstruct neural activations, identify interpretable patterns, or intervene on model behavior \cite{Fel2026shaping}. They have been used to study feature relationships and multidimensional structures in neural representations~\cite{Templeton2024,Engels2025,Fel2026}. However, the underlying feature arrangements are generally unknown, and accurate reconstruction or successful interventions do not always imply faithful recovery of the underlying features. Previous studies have identified several sources of recovery failure, including feature dependencies, sparsity constraints, and limited dictionary capacity~\cite{Leask2025,ChaninAbsorption2025,ChaninHedging2025}.

These limitations have motivated efforts to improve evaluation metrics~\cite{Makelov2025,Karvonen2025}, feature discovery architectures~\cite{Bussmann2025,Fel2026}, and theoretical guarantees for sparse representations~\cite{Nelson2026}. Nevertheless, it remains unclear how the geometric arrangement of the underlying features influences the algorithmic recovery. 
In this context, this article raises the following question.
\begin{quote}
\emph{Could feature discovery algorithms have a bias towards well-conditioned geometric arrangements?}
\end{quote}
Here, the condition number~\cite{BV2016} of a feature arrangement measures how strongly the individual contributions change when the data is perturbed. The arrangement is called well-conditioned if no active feature is close to the span of the others, and poorly conditioned otherwise.
The question matters because much of what we know about feature geometry in real networks comes from existing algorithms, such as the ones we list below. If a network contains poorly conditioned arrangements of features and the algorithms are biased against recovering them, such arrangements may be systematically underrepresented in their outputs. Consequently, observing a well-conditioned arrangement in a learned dictionary would not, on its own, imply that the true arrangement in the network is well-conditioned. Detecting such a bias in real networks is difficult without independent information about the underlying features.

\paragraph{Setting}
The feature discovery methods we consider here (see the list below) are motivated by the \emph{superposition hypothesis}~\cite{Elhage2022, bricken2023monosemanticity,huben2024sparse,Fel2026}. This hypothesis proposes that a neural network represents more features than its latent space has dimensions (see Appendix~\ref{app:neural-geometry} for details). 
Under the additive model of superposition, feature discovery is an inverse problem. The algorithms receive observations. The underlying feature dictionary, the active sets, and the individual contributions are unknown to the algorithms.
Different feature arrangements may have similar reconstructions of the observed activations (Figure~\ref{fig:feature-inverse}). 

We consider the following unsupervised methods.

\begin{itemize}
\item \emph{Sparse autoencoders} (SAEs)~\cite{huben2024sparse} learn an overcomplete dictionary of directions to approximate observed activations by sparse linear combinations of dictionary elements. Each learned feature contribution is constrained to a one-dimensional subspace. A widely used variant is the \emph{TopK} SAE~\cite{Gao2024}, which restricts the number of active directions to at most $k$. 

\item \emph{Clustering of SAE features}~\cite{Engels2025} searches for multi-dimensional features by grouping the dictionary elements of a trained SAE according to their cosine similarity. The reconstructed contributions of each cluster are analyzed to find a candidate for feature structure.
\item \emph{Block-sparse featurizers} (BSFs)~\cite{Fel2026} directly learn a dictionary of low-dimensional linear subspaces, with only few of them active at a time. There are three variants: Vanilla, Grassmannian and Group Lasso BSFs.
\item \emph{Subspace-aware SAEs} (SASAs)~\cite{Dalili2026} are a recent proposal that also replaces the single directions of an SAE by learned linear spaces, with only few of them active at a time. In addition, a nuclear-norm penalty on each encoder-decoder composition adapts the dimension of each space.
\end{itemize}

\begin{figure}[!htbp]
\centering
\resizebox{\linewidth}{!}{%
\begin{tikzpicture}[figstyle,x=1cm,y=1cm,font=\small,
  arr/.style={-{Stealth[length=2mm]},draw=black!65,line width=.65pt},
  note/.style={font=\scriptsize,align=center,text=black!75},
  head/.style={font=\footnotesize,align=center},
  panel/.style={rounded corners=3pt,line width=.55pt},
  planes/.pic={
    \fill[figblue!22] (-1.05,-.22)--(.09,-.52)--(1.05,.22)--(-.09,.52)--cycle;
    \draw[figblue!80] (-1.05,-.22)--(.09,-.52)--(1.05,.22)--(-.09,.52)--cycle;
    \fill[figred!18] (-1.05,-.06)--(-.19,-.46)--(1.05,.06)--(.19,.46)--cycle;
    \draw[figred!80] (-1.05,-.06)--(-.19,-.46)--(1.05,.06)--(.19,.46)--cycle;
    \draw[figblue,line width=.65pt,dashed] (-.89,-.187)--(.89,.187);
    \draw[figred,line width=.85pt] (-.91,-.055)--(.91,.055);
    \node[figblue,font=\scriptsize] at (-.83,.43) {$B_1$};
    \node[figred,font=\scriptsize] at (.83,-.40) {$B_2$};
  }]
  \fill[black!4,rounded corners=3pt]
    (0,-1.40) rectangle (2.65,1.40);
  \draw[panel,black!35] (0,-1.40) rectangle (2.65,1.40);
  \node[head,text=black!,font=\small] at (1.325,.99) {True features};
  \pic at (1.325,-.32) {planes};
  \draw[arr] (2.65,0)--(3.65,0);
  \node[note,font=\tiny] at (3.15,.26) {Sum};

  \fill[figblue!7,rounded corners=3pt]
    (3.65,-1.40) rectangle (6.20,1.40);
  \draw[panel,figblue!45] (3.65,-1.40) rectangle (6.20,1.40);
  \node[head,text=black!,font=\small] at (4.925,.99) {Activations};
  \begin{scope}[shift={(4.925,.00)}]
    \pgfmathsetseed{19}
    \foreach \j in {1,...,90} {
      \pgfmathsetmacro{\a}{360*rnd}
      \pgfmathsetmacro{\rr}{sqrt(rnd)}
      \pgfmathsetmacro{\xx}{.98*\rr*cos(\a)+.17*\rr*sin(\a)}
      \pgfmathsetmacro{\yy}{.43*\rr*sin(\a)+.12*\rr*cos(\a)}
      \fill[black!55,opacity=.7] (\xx,\yy) circle (.65pt);
    }
  \end{scope}
  \node[font=\footnotesize] at (4.925,-.99)
  {$x=\sum\limits_{i\in S(x)}x_i+\varepsilon$};
\node[draw=figpurple!65, fill=figpurple!6,
    rounded corners=3pt,
    align=center,
    minimum width=2.5cm,
    minimum height=1.1cm,
    inner sep=4pt]
    (method) at (8.175,0)
    {\footnotesize Feature discovery\\[4pt]
    {\scriptsize SAEs, BSFs, SASAs}};

\draw[arr] (6.20,0)--(method.west);

  \draw[draw=black!65,line width=.65pt] (method.east)--(9.92,0);
  \draw[arr] (9.92,0)|-(10.55,1.02);
  \draw[arr,draw=figred!85!black] (9.92,0)|-(10.55,-1.02);
  \fill[figblue!6,rounded corners=3pt]
    (10.55,.12) rectangle (13.45,1.92);
  \draw[panel,figblue!65] (10.55,.12) rectangle (13.45,1.92);
  \node[head] at (12,1.66) {Faithful recovery};
  \pic at (12,.88) {planes};
  \fill[figred!6,rounded corners=3pt]
    (10.55,-1.92) rectangle (13.45,-.12);
  \draw[panel,figred!65] (10.55,-1.92) rectangle (13.45,-.12);
  \node[head] at (12,-.38) {Different recovery};
  \begin{scope}[shift={(12,-1.24)}]
    \draw[figpurple,line width=1.1pt] (-1.05,0)--(1.05,0);
    \draw[figblue,line width=1.05pt] (-.35,-.43)--(.35,.43);
    \draw[figred,line width=1.05pt] (-.72,.39)--(.72,-.39);
    \fill (0,0) circle (.9pt);
    \node[figpurple,font=\scriptsize] at (.96,.17) {$L_0$};
    \node[figblue,font=\scriptsize] at (.51,.43) {$L_1$};
    \node[figred,font=\scriptsize] at (.88,-.43) {$L_2$};
  \end{scope}
  \node[font=\footnotesize,align=center] at (6.725,-2.27)
    {\emph{Accurate reconstruction does not imply accurate feature recovery}};
\end{tikzpicture}%
}
\caption{Feature discovery as an inverse problem. The same observations may admit different approximate feature decompositions (schematic illustration).}
\label{fig:feature-inverse}
\end{figure}

\paragraph{Our contribution}
Our approach is geometric. We investigate how feature recovery failures depend on the geometry of the underlying features and what they imply for geometric interpretation. For us, a feature arrangement is a configuration of linear subspaces. We quantify the numerical sensitivity of decomposing the data into the contributions of the active features under the superposition hypothesis. For this, we apply the theory of the condition number of join decompositions by Breiding-Vannieuwenhoven~\cite{BV2016}. The condition number accounts for all active blocks jointly instead of measuring pairwise interaction.

In our experiments, we vary the geometric arrangements while keeping the distribution of active feature sets fixed. This experimental design helps to distinguish the influence of geometry from that of feature co-occurrence. At large ground-truth condition numbers, we observe that the algorithms often merge or split features (i.e., one recovered block represents several true features, or one true feature is spread over several recovered blocks) and report significantly smaller condition numbers for the arrangement they recover. In Experiment~1 from Section \ref{sec:experiments}, merging also arises when the decoder is initialized at the true features. Experiment~4 considers groups of features with nearly common directions, and Experiment~5 investigates the interaction between conditioning and dictionary size.
We further show that decompositions on nonlinear feature manifolds can be substantially better conditioned than for their linear spans (Section~\ref{sec:nonlinear}). 

Moreover, we provide two mathematical results in the appendix. First, we prove in Theorem \ref{ref_thm1} that for a given dictionary of generically embedded smooth manifolds, the contributions and the set of active blocks are determined by the data. The second result is Theorem \ref{thm:implicit_penalty}. For a simplified linear featurizer, we prove that the reconstruction loss contains a term that grows with the square of the condition number of the recovered arrangement. Additionally, Experiment~6 investigates the connection between the theoretical result from the theorem and the empirical recovery failures. This gives a possible mechanism by which training may favor well-conditioned arrangements.

The paper is organized as follows. Section~\ref{sec:conditioning} introduces the condition number from \cite{BV2016}. Section~\ref{sec:experiments} contains the experiments, and Section~\ref{sec:nonlinear} treats nonlinear features. The appendix describes the setting (Appendix~\ref{app:neural-geometry}), proves the two mathematical results (Appendices~\ref{app:identifiability} and~\ref{app:loss}), examines the cost of consistency in the sense of Theorem~\ref{thm:implicit_penalty} and the role of active block selection (Appendix~\ref{app:exp6}), and gives the full experimental results (Appendix~\ref{app:experimental-results}).

\paragraph{Related work.}

\subparagraph{Geometry learned by networks.}
Elhage et al.~\cite{Elhage2022} study which geometric arrangements of features a network learns. In their toy models, sparse features are packed non-orthogonally, and correlated features are, depending on the available space, kept orthogonal, placed side by side, or merged into one. More recently, Michaud et al.~\cite{michaud2026charactercount} investigate character count representations in language models and show how their geometry varies across layers and input contexts. Their findings suggest that the structure of the prediction task accounts for several aspects of the observed geometry. We ask the complementary question: which arrangements \emph{can} a discovery algorithm report?

\subparagraph{Multidimensional features and their discovery.} Several studies have identified multidimensional geometric structures in neural representations. Engels et al.~\cite{Engels2025} develop a notion of irreducible multidimensional features and discover circular representations of days of the week and months of the year using clusters of SAE latents. Gurnee et al.~\cite{Gurnee2025} investigate the geometry of character count representations and their role in transformer computations. Modell et al.~\cite{Modell2025} study conditions under which representation manifolds preserve the intrinsic geometry of continuous features. Fel et al.~\cite{FelRabbitHull2026} study the geometry of visual representations in DINOv2. They propose the \emph{Minkowski Representation Hypothesis}, in which representations are formed by sums of convex combinations. This extends the geometric model of features beyond individual linear directions. Wurgaft et al.~\cite{Wurgaft2026} address the relationship between activation geometry and model behavior. Their experiments show that interventions along activation manifolds can produce behavioral trajectories closer to the model's own than linear interventions do. Block-sparse featurizers~\cite{Fel2026} and subspace-aware SAEs~\cite{Dalili2026} were designed to recover such multi-dimensional structure directly. Claims of this kind use dictionaries learned from activations, which is why it matters whether those dictionaries can report the faithful arrangement that is actually present.

\subparagraph{Known failure modes of feature discovery.} Other studies question how the features recovered by discovery algorithms should be interpreted. Bhalla et al.~\cite{Bhalla2026} study how sparsity affects the allocation of SAE directions to feature manifolds. Michaud et al.~\cite{michaud2026charactercount} observe that groups of SAE latents associated with a manifold can fail to recover its geometry. Other studies identify recovery failures including feature absorption and feature hedging~\cite{ChaninHedging2025} when an SAE is too narrow and mixes components of correlated features. Leask et al.~\cite{Leask2025} question whether SAEs recover a unique and complete set of atomic features. Using SAE stitching, they show that smaller dictionaries miss features captured by larger ones. Using meta-SAEs, they show that learned latents can be decomposed into other interpretable latents. Chanin et al.~\cite{ChaninAbsorption2025} demonstrate that feature absorption can occur even when the ground-truth feature directions are mutually orthogonal, provided that their activations form a hierarchy. Dorrell~\cite{Dorrell2026} derives necessary local optimality conditions in nonnegative dictionary learning. These conditions relate decoder directions to the distribution of their activations and explain hierarchical feature splitting and absorption. 
Cammarata~\cite{Cammarata2026} questions superposition itself, arguing that some apparently polysemantic neurons respond to patterns shared across different inputs, and presents a case in which an SAE splits such a shared representation into separate features.
Bussmann et al.~\cite{Bussmann2025} jointly train nested SAE dictionaries of increasing size. Templeton et al.~\cite{Templeton2024} organize SAE features of a large language model by the cosine similarity of their directions and observe \emph{feature splitting}: a feature of a small dictionary is replaced by several related features in a larger one. They also name misleading forms of splitting as a possible shortcoming and consider higher-dimensional feature manifolds in superposition plausible. In our experiments, splitting and merging occur even at fixed dictionary size as the conditioning of the generating features changes, but it remains an open question whether part of the splitting observed in large models is related to conditioning. 
By contrast, we study how the joint conditioning of ground-truth features affects their recovery by varying their geometric arrangement while keeping the distribution of active feature sets fixed. In Experiments 1--3 and 5, the active features and their coefficients have the same distribution in all settings, and only the subspaces change. Differences in recovery are therefore effects of the geometry of the arrangement and not of how the data are sampled.

\subparagraph{Sparse recovery and dictionary learning.}
For a fixed dictionary, classical block-sparse recovery results rely on the block restricted isometry property (RIP)~\cite{EldarMishali2009} or block coherence~\cite{EldarKuppingerBolcskei2010}. Block coherence measures pairwise interactions between subspaces, whereas the join condition number~\cite{BV2016} we consider here measures the sensitivity of the decomposition with respect to the entire active configuration. For nonlinear manifolds, the condition number can be computed from their tangent spaces at the summands (see Section \ref{sec:nonlinear} below).
 
When the dictionary is unknown, its recovery is a separate inverse problem. Garfinkle and Hillar~\cite{Garfinkle2019} establish conditions for dictionary uniqueness and stability under noise. Cui et al.~\cite{CuiLimits2026} show that, under their model assumptions, exact feature recovery by SAEs requires extreme sparsity. Barin Pacela et al.~\cite{BarinPacela2026} find that replacing the SAE encoder with iterative sparse inference does not improve the ground-truth recovery. Nelson et al.~\cite{Nelson2026} connect the approximate restricted isometry property of learned dictionaries to the near-identifiability of their sparse codes. 

\subparagraph{Evaluation.}
Makelov et al.~\cite{Makelov2025} evaluate SAE latents against supervised dictionaries in terms of feature disentanglement and control, without requiring exact recovery. Karvonen et al.~\cite{Karvonen2025} introduce SAEBench, which includes evaluations of interpretability, disentanglement, and unlearning. Chanin~\cite{ChaninBenchmark2026} finds that some metrics correlate poorly with ground-truth recovery on synthetic data.

\bigskip
\section{Geometric conditioning of feature decomposition}
\label{sec:conditioning}

Cosine similarity is commonly used to study the geometry of learned features~\cite{Templeton2024}. Under the superposition hypothesis, several features may be active simultaneously. If every pair of features is well separated, can we reliably recover their individual contributions from their sum? 

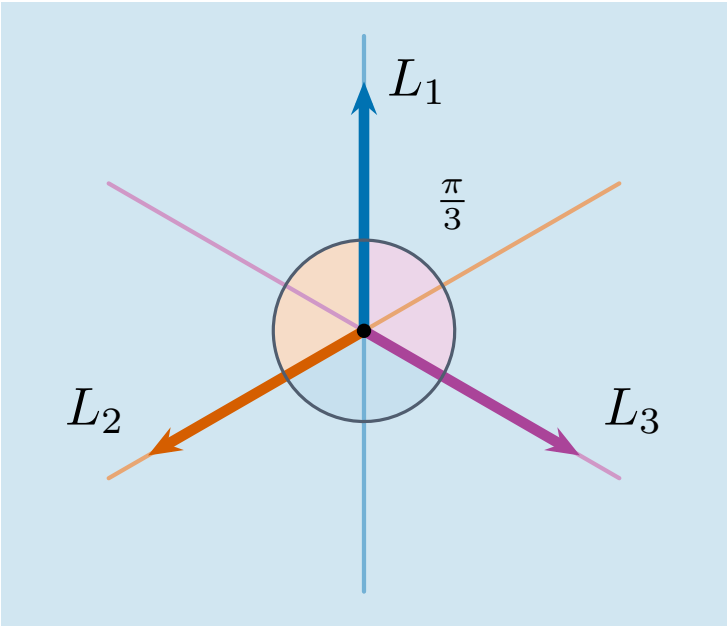
\begin{figure}[!htbp]
\centering
\begin{tikzpicture}[scale=1.5, figstyle]
  \fill[figblue!18] (-1.6,-1.3) rectangle (1.6,1.45);
  \fill[figred!22] (0,0) -- (90:0.4) arc (90:210:0.4) -- cycle;
  \fill[figblue!22] (0,0) -- (210:0.4) arc (210:330:0.4) -- cycle;
  \fill[figpurple!22] (0,0) -- (330:0.4) arc (330:450:0.4) -- cycle;
  \draw[draw=figblue!55, line width=0.8pt] (270:1.15) -- (90:1.3);
  \draw[draw=figred!55, line width=0.8pt] (30:1.3) -- (210:1.3);
  \draw[draw=figpurple!55, line width=0.8pt] (150:1.3) -- (330:1.3);
  \draw[figvector=figblue] (0,0) -- (90:1.1) node[right] {$L_1$};
  \draw[figvector=figred] (0,0) -- (210:1.1) node[above left] {$L_2$};
  \draw[figvector=figpurple] (0,0) -- (330:1.1) node[above right] {$L_3$};
  \draw[figarc] (90:0.4) arc (90:210:0.4);
  \draw[figarc] (210:0.4) arc (210:330:0.4);
  \draw[figarc] (330:0.4) arc (330:450:0.4);
  \node at (55:0.68) {\small $\frac{\pi}{3}$};
  \fill (0,0) circle (0.9pt);
\end{tikzpicture}
\caption{The Mercedes configuration: three lines in a common plane. Any two features have $\kappa = \sqrt{2}$, but all three together have $\kappa = \infty$.}
\label{fig:mercedes}
\end{figure}

Consider the three one-dimensional features in Figure~\ref{fig:mercedes}, spanned by unit vectors $u_1, u_2, u_3$ with pairwise cosine similarity $-1/2$. When only two of these lines are active and their identities are known, we can uniquely and stably recover both contributions from their sum. When all three are active, however, the contributions cannot be uniquely recovered since $u_1+u_2+u_3=0$. Consequently, infinitely many decompositions yield the same observation.

Even when the decomposition is unique, its recovery can be unstable. Suppose we observe the sum of two vectors, each lying on a different line. If those two lines are given and are not parallel, there is a unique way to decompose the observed vector into its two contributions. However, when the two lines are nearly parallel, even a small change in the observed vector can yield large changes in the individual contributions.

Feature discovery algorithms face an additional difficulty. The lines themselves are unknown and must be learned from the observations. An algorithm may learn a different arrangement of lines that reconstructs the observed data accurately without recovering the original structure. The same issues happen for higher-dimensional feature subspaces.

We therefore distinguish three distinct questions. Is the decomposition unique? How sensitive is it to perturbations in the data? Can we recover the underlying features when they are unknown?

In this section, we study the second question using the geometry of join decompositions and the condition number theory~\cite{BV2016, BV2021}. The first question is addressed by Theorem \ref{ref_thm1} in the appendix. In Section~\ref{sec:experiments}, we investigate the third question experimentally.

\paragraph{Condition number theory.}
The superposition hypothesis says that a point $x$ in latent space $\mathbb R^n$ can be decomposed as 
$$x = x_1+\cdots +x_b,$$
where $x_i \in B_i$ is a point in a low-dimensional linear space $B_i$, called \emph{block}. The algorithms listed above learn these decompositions by learning a dictionary of linear spaces 
$D = \{B_1,\ldots,B_G\}$
together with a function 
$$\varphi: \mathbb R^n \to 2^D$$
that maps $x\in \mathbb R^n$ to its active blocks. If $B\in\varphi(x)$, we also say that a block $B$ \emph{fires} on $x$. 

Typically, $\varphi$ is learned by an encoder-decoder. On a high level, for given active blocks $B_{i}, i\in\varphi(x),$ the encoder estimates an approximation of the decomposition $(x_1,\ldots,x_b)$ and the decoder then maps this decomposition back by superposition. In dictionary learning terms, the encoder estimates $\varphi$ and the coefficients $z_i$, and the decoder maps each vector to a contribution $\widehat{x}_i=D_i z_i\in B_i$ and reconstructs $x$ by superposition, 
$$
\widehat{x}=\sum_{i\in\varphi(x)}\widehat{x}_i.
$$ 
The reconstruction loss $\mathcal L$ compares the decoded point $\widehat{x}$ with the original $x$:
\begin{equation}\label{loss}\mathcal L = \mathbb E\, \Vert x-\hat x\Vert^2.\end{equation}
Therefore, for a given dictionary and active set, such algorithms implicitly compute a \emph{join decomposition problem}~\cite{BV2016}. That is, they solve the inverse problem of computing 
$\psi(x)=(x_1,\ldots,x_b)$ given $x=x_1+\cdots+x_b$. How accurately the individual contributions can be recovered from an approximate reconstruction depends on the conditioning of this inverse problem \cite{BV2016, BV2021}.

The condition number $\kappa$ of the join decomposition problem was studied in \cite{BV2016}. It measures how much the decomposition can change when the data is slightly perturbed. 
The accuracy that any algorithm for computing $\psi(x)$ can achieve is limited by $\kappa$. In floating point arithmetic with unit roundoff $u$ the best relative error of \emph{any} algorithm is $\kappa_{\mathrm{rel}}\cdot u$, where $\kappa_{\mathrm{rel}} = \kappa \cdot \frac{\Vert x\Vert}{\Vert \psi(x)\Vert}$ is the relative condition number (since floating point arithmetic introduces relative errors) \cite{Higham1996,Wilkinson1963, BC2013}. This has implications for feature discovery under the superposition hypothesis. For a fixed dictionary, even a unique decomposition can be highly sensitive to perturbations in the data. Since existing feature discovery algorithms learn the dictionary and rely on implicitly solving the join decomposition, their numerical performance directly depends on $\kappa$. It is therefore natural to ask whether $\kappa$ affects which features they recover.

In our experiments $\Vert x\Vert/\Vert\psi(x)\Vert$ is of order $1$, so $\kappa_{\mathrm{rel}}$ and $\kappa$ are of the same order of magnitude. Furthermore, in Experiments 1--3 and 5 we have $1\leq \kappa\leq 20$. Rounding errors alone could not explain the effects we see in our experiments, since for $\kappa\leq 20$, the expected loss of precision due to conditioning is at most about one decimal digit. In our experiments, we add independent Gaussian noise with standard deviation $0.01$ to each coordinate. To first order, the norm of a perturbation can be amplified by a factor of up to $\kappa$.

By \cite[Theorem 1.1]{BV2016}, the condition number of the join decomposition at $x=x_1+\cdots+x_b$ can be computed as 
\begin{equation}\label{formula_kappa}\kappa = \frac{1}{\sigma_{\min}([U_1\, \cdots \, U_b])},
\end{equation}
where $\sigma_{\min}$ denotes the smallest singular value and $U_i$ is a matrix with orthonormal columns that form a basis for $B_i$.
An arrangement with small $\kappa$ is called \emph{well-conditioned}. An arrangement with $\kappa = \infty$ is said to be \emph{ill-posed}. The metric-geometric interpretation of  \cite[Theorem 1.3]{BV2016} gives an alternative characterization of the condition number. The theorem states that the inverse of $\kappa$ is equal to how close the configuration $B_1,\ldots,B_b$ is to being non-transverse, meaning how close they are to being in a special position so that $\dim(B_1+\cdots+B_b) < \dim(B_1) +\cdots+\dim(B_b)$. Randomly placed blocks are in general position with probability one, and they satisfy $\kappa <\infty$. On the other hand, configurations of blocks with $\kappa = \infty$ are \emph{special}.

For instance, if we have $b=2$ linear spaces, then
\begin{equation}\label{kappa-for-two}
\kappa = \frac{1}{\sqrt{1-\cos(\theta)}},
\end{equation}
where $\theta$ is the smallest principal angle between $B_1$ and $B_2$.

Nevertheless, $\kappa$ measures condition more finely than just comparing pairwise angles between linear spaces. For instance, we can have three lines $L_1,L_2,L_3$ in a common plane, such that their pairwise angles are all $\frac{\pi}{3}$ (the so-called \emph{Mercedes configuration}), see Figure~\ref{fig:mercedes}. Since the three lines share a plane we have $\dim(L_1+L_2+L_3)=2<3 = \dim(L_1) + \dim(L_2) + \dim(L_3)$ and so $\kappa = \infty$ in this case. The join decomposition problem for the three lines hence is ill-posed. By contrast, any pair of lines has condition number $\sqrt{2}$, so their decomposition problem suffers minimal loss of precision.

\bigskip
\section{Experiments}\label{sec:experiments}
The condition number measures the sensitivity of a decomposition for a given configuration of features. In feature discovery, however, the configuration itself must be learned. In this section, we investigate our very question: Does the conditioning of the underlying configuration influence which features an algorithm recovers? Our control is the geometry of the configurations. 

We generate synthetic data with known features and systematically vary the condition number of their geometric arrangement. This allows us to compare the condition number of the generating configuration (the \emph{true condition number}) with that of the configuration recovered by each method (the \emph{reported condition number}).

\begin{figure}[ht]
\centering
\begin{tikzpicture}
\begin{groupplot}[group style={group size=3 by 1, horizontal sep=4mm, yticklabels at=edge left},
  width=0.39\textwidth, height=5cm, xmode=log, ymode=log, xmin=0.8, xmax=26, ymin=0.9, ymax=26,
  xtick={1,2,3,5,10,20}, xticklabels={1,2,3,5,10,20}, ytick={1,2,3,5,10,20}, yticklabels={1,2,3,5,10,20},
  xlabel={true $\kappa$}, tick label style={font=\scriptsize}, label style={font=\small},
  title style={font=\small}, legend style={font=\scriptsize, draw=none, legend columns=6,
  /tikz/every even column/.append style={column sep=2mm}}]
\nextgroupplot[title={Exp.~1: plane and line}, ylabel={reported $\kappa$}]
\addplot[figgray, line width=0.7pt, no marks, forget plot] coordinates {(0.9,0.9) (24,24)};
\addplot[only marks, mark=o, mark size=1.5pt, color=figblue, forget plot] coordinates {(0.89,1.22) (0.89,1) (0.89,1.01) (0.89,1.01) (0.89,1.06) (0.89,1.01) (0.89,1.01) (0.89,1) (0.89,1.08) (0.89,8.38) (0.89,5.6) (0.89,1.02) (0.89,1.02) (0.89,1.02) (0.89,1.04) (0.89,1.01) (0.89,1.03) (1.78,1.79) (1.78,1.75) (1.78,1.7) (1.78,1.78) (1.78,1.77) (1.78,1.76) (1.78,1.68)};
\addplot[only marks, mark=triangle*, mark size=1.5pt, color=figred, forget plot] coordinates {(2.83,1) (2.83,1) (2.83,1) (2.83,1) (2.83,1) (2.83,1) (2.83,1) (2.83,1.03) (4.72,1) (4.72,6.88) (4.72,1.03) (9.45,1) (9.45,1) (9.45,1) (9.45,1) (9.45,1) (9.45,1) (9.45,2.93) (9.45,1) (9.45,4.07) (9.45,3.86) (9.45,1.04) (9.45,1.03) (18.9,1) (18.9,1) (18.9,1) (18.9,1) (18.9,1) (18.9,5.45) (18.9,1) (18.9,5.37) (18.9,1.04) (18.9,1.03)};
\addplot[only marks, mark=square*, mark size=1.5pt, color=figpurple, forget plot] coordinates {(1,1.15) (2,9.04) (2,1.1) (2,7.81) (2,1.09) (2,1.4) (2,1.34) (2,1.03) (2,1.25) (2,1.24) (2,1.18) (3,1.11) (3,5.89) (3,6.74) (3,1.1) (3,1.17) (3,1.03) (3,1.05) (3,1.02) (3,1.02) (5,3.5) (5,4.92) (5,1.97) (5,1.19) (5,4.03) (5,4.43) (5,1.88) (5,3.36) (5,1.2) (5,1.48) (5,1.03) (5,1.03) (5,1.05) (5,1.01) (5,1.02) (10,2.18) (10,2.05) (10,1.03) (10,1.05) (10,1) (10,1.01) (20,2.57) (20,4.27) (20,1.06) (20,1.03) (20,1.05) (20,1) (20,1.01)};
\addplot[only marks, mark=diamond*, mark size=1.5pt, color=black, forget plot] coordinates {(2.12,1.11) (3.18,6.43) (21.2,1.02)};
\nextgroupplot[title={Exp.~2: three lines}, legend to name=leg:kappa]
\addplot[figgray, line width=0.7pt, no marks, forget plot] coordinates {(0.9,0.9) (24,24)};
\addlegendimage{figgray, line width=0.7pt}\addlegendentry{reported $=$ true}
\addlegendimage{only marks, mark=o, mark size=1.5pt, color=figblue}\addlegendentry{correct}
\addplot[only marks, mark=o, mark size=1.5pt, color=figblue, forget plot] coordinates {(0.89,1.01) (0.89,1.01) (0.89,1.04) (0.89,1.01) (0.89,1.04) (0.89,1.02) (0.89,1.01) (0.89,1.01) (0.89,1.04) (0.89,1.02) (0.89,1.04) (0.89,1.02) (0.89,1.02) (0.89,1.01) (0.89,1.01) (0.89,1) (0.89,1) (0.89,1.01) (0.89,1.02) (0.89,1.09) (0.89,1.01) (0.89,1) (0.89,1.07) (0.89,1.13) (0.89,1.11) (0.89,1.1) (0.89,1.1) (0.89,1.09) (0.89,1.05) (0.89,1.09) (1.78,1.88) (1.78,1.93) (1.78,1.86) (1.78,3.95) (1.78,1.87) (1.78,1.93) (1.78,1.83) (1.78,1.93) (1.78,1.7) (1.78,1.74) (1.78,1.47) (1.78,1.47) (1.78,1.54) (1.78,1.48) (2.67,2.5)};
\addlegendimage{only marks, mark=triangle*, mark size=1.5pt, color=figred}\addlegendentry{falsely merged}
\addplot[only marks, mark=triangle*, mark size=1.5pt, color=figred, forget plot] coordinates {(1.89,1.59) (1.89,1.52) (1.89,1.61) (1.89,1.51) (1.89,1.46) (1.89,1.46) (1.89,1.49) (1.89,1.21) (2.83,1.91) (2.83,1.81) (2.83,1) (2.83,1.84) (2.83,1.96) (2.83,1.88) (2.83,2.02) (2.83,1.77) (2.83,2.06) (2.83,1.8) (2.83,1.97) (2.83,1.21) (2.83,1) (2.83,1) (2.83,1) (2.83,1) (4.72,2.49) (4.72,1) (4.72,1) (4.72,1) (4.72,1) (4.72,1) (4.72,1) (9.45,1) (9.45,1) (9.45,1) (9.45,1) (9.45,1) (18.9,1) (18.9,1) (18.9,1) (18.9,1)};
\addlegendimage{only marks, mark=square*, mark size=1.5pt, color=figpurple}\addlegendentry{falsely split}
\addplot[only marks, mark=square*, mark size=1.5pt, color=figpurple, forget plot] coordinates {(2,1.56) (2,1.58) (2,1.62) (2,1.5) (2,1.63) (2,1.58) (2,1.5)};
\addlegendimage{only marks, mark=diamond*, mark size=1.5pt, color=black}\addlegendentry{merged and split}
\addplot[only marks, mark=diamond*, mark size=1.5pt, color=black, forget plot] coordinates {(2.12,1.25) (3.18,1.03) (3.18,1.38) (3.18,1.04) (3.18,1.04) (3.18,1.38) (3.18,1.02) (3.18,1.03) (3.18,1.3) (3.18,1.04) (3.18,1.04) (3.18,1.14) (3.18,1.02) (3.18,1.19) (5.3,1.94) (5.3,1.68) (5.3,1.67) (5.3,2.3) (5.3,1.44) (5.3,1.61) (5.3,1.54) (5.3,1.04) (5.3,1.06) (5.3,1.05) (5.3,1.04) (5.3,1.03) (5.3,1.04) (5.3,1.12) (5.3,1.06) (5.3,1.2) (5.3,1.04) (5.3,1.03) (5.3,1.04) (5.3,1.16) (5.3,1.54) (5.3,1.14) (5.3,1.12) (10.6,2.8) (10.6,5.31) (10.6,1.07) (10.6,2.53) (10.6,1.11) (10.6,1.66) (10.6,1.06) (10.6,1.04) (10.6,1.06) (10.6,1.05) (10.6,1.05) (10.6,1.03) (10.6,1.03) (10.6,1.04) (10.6,1.14) (10.6,1.24) (10.6,1.05) (10.6,1.03) (10.6,1.03) (10.6,1.13) (10.6,1.11) (10.6,1.75) (10.6,1.06) (10.6,1.1) (10.6,1.11) (21.2,2.42) (21.2,9.05) (21.2,1.06) (21.2,3.57) (21.2,1.11) (21.2,1.09) (21.2,1.09) (21.2,1.06) (21.2,1.04) (21.2,1.05) (21.2,1.06) (21.2,1.05) (21.2,1.04) (21.2,1.04) (21.2,1.04) (21.2,1.05) (21.2,1.06) (21.2,1.05) (21.2,1.06) (21.2,1.08) (21.2,1.1) (21.2,1.11) (21.2,1.11) (21.2,1.06) (21.2,1.11) (21.2,1.11)};
\addlegendimage{only marks, mark=x, mark size=1.5pt, color=figgray}\addlegendentry{other}
\nextgroupplot[title={Exp.~3: two planes}]
\addplot[figgray, line width=0.7pt, no marks, forget plot] coordinates {(0.9,0.9) (24,24)};
\addplot[only marks, mark=o, mark size=1.5pt, color=figblue, forget plot] coordinates {(0.89,1.01) (0.89,1) (0.89,1.01) (0.89,1.01) (0.89,6.06) (0.89,1.01) (0.89,1.01) (0.89,1) (0.89,1.01) (0.89,6.4) (0.89,1.06) (0.89,1.02) (0.89,10.6) (0.89,1.05) (0.89,1.03) (0.89,10.3) (1.78,1.67) (1.78,1.74) (1.78,1.83) (1.78,1.78) (1.78,1.69) (1.78,1.77) (1.78,1.85) (1.78,6.12) (1.78,1.76) (2.67,2.32)};
\addplot[only marks, mark=triangle*, mark size=1.5pt, color=figred, forget plot] coordinates {(4.72,1.04) (9.45,1.05) (18.9,1.05)};
\addplot[only marks, mark=square*, mark size=1.5pt, color=figpurple, forget plot] coordinates {(1,1.2) (1,1.13) (2,9.15) (2,1.04) (2,1.56) (2,1.47) (2,1.32) (2,16.6) (2,14.7) (2,1.18) (2,1.4) (3,1.99) (3,1.06) (3,1.82) (3,1.12) (3,1.1) (3,1.56) (3,1.96) (3,1.43) (3,1.53) (3,1.04) (3,1.38) (3,1.05) (3,1.71) (3,1.68) (3,1.38) (3,1.02) (3,1.01) (5,1.7) (5,1.63) (5,1.62) (5,1.48) (5,1.04) (5,6.34) (5,1.67) (5,1.64) (5,10.9) (5,1.39) (5,3.24) (5,6.9) (5,1.05) (5,1.05) (5,1.04) (5,1.01) (5,1.01) (10,3.25) (10,2.55) (10,8.01) (10,1.78) (10,1.04) (10,1) (10,2.7) (10,8.53) (10,7.44) (10,1.72) (10,6.7) (10,1.05) (10,1.05) (10,1.04) (10,1.01) (10,1.01) (20,4.35) (20,4.04) (20,6.77) (20,1.02) (20,1.04) (20,1) (20,4.08) (20,8.29) (20,6.09) (20,1.03) (20,7.63) (20,1.06) (20,1.05) (20,1.05) (20,1.01) (20,1.01)};
\addplot[only marks, mark=diamond*, mark size=1.5pt, color=black, forget plot] coordinates {(10.6,5.67) (21.2,5.64)};
\end{groupplot}
\end{tikzpicture}

\pgfplotslegendfromname{leg:kappa}
\caption{The three plots summarize the experiments 1--3. Every point is one run. Points below the line report a smaller condition number for the recovered features than the truth. The plots show runs of methods that are correct in at least 4 of 6 runs at $\kappa=1$ (Experiment~1: Vanilla BSF, SASA, TopK SAE; Experiment~2: Vanilla BSF, SASA, TopK SAE, SAE with clustering, Grassmannian BSF; Experiment~3: Vanilla BSF, SASA, TopK SAE). A bias towards the lower half of the plots is visible.}
\label{fig:kappa}
\end{figure}
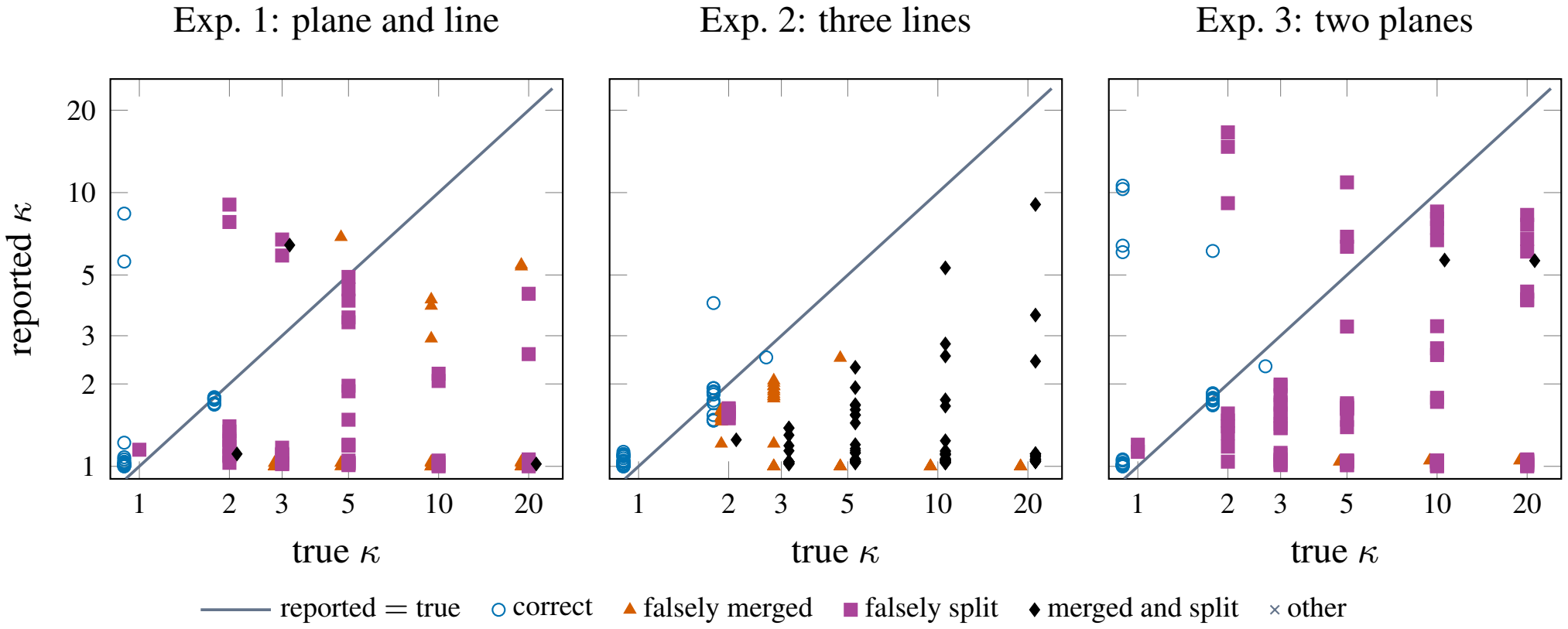

\paragraph{Main observation.}
Figure~\ref{fig:kappa} summarizes our findings for Experiments 1--3 labeled (1) a plane and a line, (2) three lines, and (3) two planes. As the true condition number increases, the methods increasingly fail to recover the original features. Although the types of errors differ across configurations, the recovered configurations tend to be significantly better conditioned than the original ones. For $\kappa=10$ and $20$, all 132 runs shown in Figure~\ref{fig:kappa} yield a reported condition number smaller than the true one.

In Experiments~1--3, we investigate how this discrepancy occurs through feature merging and splitting. Experiment~4 examines groups of features with nearly common directions. Experiment~5 investigates the interaction between conditioning and dictionary size. The full results are given in Appendix~\ref{app:experimental-results}.

\paragraph{Data.} In Experiments 1--3 and 5, a configuration of lines and planes is placed in $\mathbb R^n$ with $n=64$. We explain each configuration in the subsections below. We also add 32 random lines and 32 random planes to each configuration. Each data point is generated by choosing $b=5$ blocks $B_1,\ldots,B_5$ uniformly at random, without repetition, from all blocks (those of the configuration and the 64 random ones), and setting $$x = x_1+\cdots+x_5+\varepsilon,$$ where each $x_i\in B_i$ is a standard Gaussian vector in $B_i$, and the $x_i$ are independent given the $B_i$. The noise $\varepsilon\in\mathbb R^n$ is Gaussian with standard deviation $0.01$ in each coordinate. Finally, we rescale all data by a constant such that $\mathbb E\Vert x\Vert^2=n$. We train on 200,000 points. Experiment~4 uses a different data set, described there.

\paragraph{Methods.} All methods have a dictionary of 256 directions and use 10 active code dimensions per point. This means that for BSF we have a dictionary of size $G= 128$ and each block has dimension~2. There are 5 blocks firing at a data point $x$, which gives $10=2\cdot 5$ active code dimensions. For the BSFs we use the code of~\cite{Fel2026}.

The TopK SAE is the Vanilla BSF with blocks of dimension~1, so its codes are signed. It has $G=256$ directions, of which 10 fire at a point. For clustering, we group the directions of this SAE into 128 clusters by spectral clustering with angular similarity, as in~\cite{Engels2025}. For SASA we use the group gate and the nuclear-norm penalty of~\cite{Dalili2026} with their default weight, in our own training loop. 

For each training method, we choose the learning rate (the step size of training) among three values (for SASA $0.001$, $0.003$, $0.01$; for the rest $0.003$, $0.01$, $0.03$), such that we get the smallest reconstruction error on held-out data for the plane and line with $\kappa=1$. We then use this learning rate for all $\kappa$ and for Experiments 2, 3 and 5.

\paragraph{Evaluation.}
A \emph{candidate} is a block of a BSF or SASA, a direction of the TopK SAE, or a cluster of SAE directions. For each ground-truth feature in the configuration, we independently select the candidate that best reconstructs its contribution measured by $R^2$.

We evaluate feature recovery through the activation patterns and geometric coverage of the candidates. A candidate is \emph{shared} if it responds to several features. We record \emph{merging} if a shared candidate is the best match for at least two of these features and \emph{splitting} for other forms of sharing or fragmentation of a feature across candidates. Correct recovery requires that the features are separated and geometrically covered.

We compute the \emph{reported condition number} from the effective subspaces of all matched or responding candidates counting each candidate once.

\subsection{Experiment 1: A plane and a line}

\subsubsection*{Feature recovery under increasing condition number}

We consider two ground-truth blocks $P,L\subset\mathbb R^n$, where $P$ is a plane and $L$ is a line at angle $\theta$ to $P$. By \eqref{kappa-for-two}, $\kappa=(1-\cos(\theta))^{-1/2}$. We vary $\theta$ to obtain $\kappa\in\{1,2,3,5,10,20\}$, while keeping the block dimensions fixed. The decomposition on the two ground-truth blocks is unique in all settings, but its sensitivity increases with $\kappa$. We investigate whether the two blocks are recovered separately.

Table~\ref{tab:exp1} shows the results, and Figure~\ref{fig:kappa} compares true and reported condition numbers for Experiments 1--3. At $\kappa=1$, the Vanilla BSF and TopK SAE recover both features correctly in all six runs, SASA in five, the Grassmannian BSF in three, and the Group Lasso BSF in one. Clustering splits in every run. For $\kappa\geq3$, no method recovers both features correctly. The Vanilla BSF and SASA mostly merge $P$ and $L$ at $\kappa=10,20$ and split $P$ at $\kappa=5$, while the TopK SAE mostly splits~$P$. The reported condition numbers are often well below the true ones, particularly at $\kappa=10,20$. The contribution $R^2$ does not decrease monotonically with $\kappa$: for the Vanilla BSF, it increases from $0.59$ at $\kappa=5$ to $0.83$ at $\kappa=20$, despite incorrect recovery in both settings. We examine the role of initialization and training below.

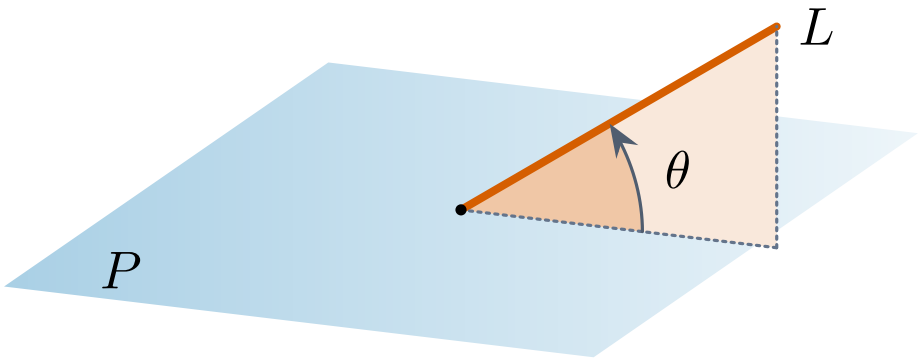
\begin{figure}[!htbp]
\centering
\begin{tikzpicture}[x={(-0.55cm,-0.38cm)}, y={(1cm,-0.12cm)}, z={(0cm,1cm)}, scale=1.5, figstyle]
  \shade[left color=figblue!34, right color=figblue!7] (-1.3,-1.3,0) -- (1.3,-1.3,0) -- (1.3,1.3,0) -- (-1.3,1.3,0) -- cycle;
  \fill[figred!14] (0,0,0) -- (0,1.7*0.819,0) -- (0,1.7*0.819,1.7*0.574) -- cycle;
  \fill[figred!35] (0,0,0) -- plot[domain=0:35, samples=20] (0,{0.8*cos(\x)},{0.8*sin(\x)}) -- cycle;
  \node at (1.0,-0.95,0) {$P$};
  \draw[figline=figred] (0,0,0) -- (0,1.7*0.819,1.7*0.574) node[right] {$L$};
  \draw[fighelper] (0,0,0) -- (0,1.7*0.819,0);
  \draw[fighelper] (0,1.7*0.819,0) -- (0,1.7*0.819,1.7*0.574);
  \draw[figarc, ->] plot[domain=0:35, samples=20] (0,{0.8*cos(\x)},{0.8*sin(\x)});
  \node at (0,{1.0*cos(17)},{1.0*sin(17)}) {$\theta$};
  \fill (0,0,0) circle (0.7pt);
\end{tikzpicture}
\caption{Experiment 1: a plane $P$ and a line $L$ in $\mathbb R^3$ at angle $\theta$.}
\label{fig:plane-line}
\end{figure}

\subsubsection*{Feature recovery before and after training}
\label{sec:before-after}

To determine whether merging arises during training, we initialize the decoder of the Vanilla BSF at the true decoder bases. Then, we fit the encoder to coefficients obtained from least squares with known support by ridge regression, and set the unused 62 block encoders to zero. At $\kappa=20$, $P$ and $L$ initially have distinct matched candidates, although $P$'s block also fires on points where $L$ is active but $P$ is not. After training, the two features share a matched candidate in all three runs. The reported condition number drops from 20 to 1 and the validation error from 7.09 to 4.14, while the contribution $R^2$ changes only slightly.

Merging occurs in all three runs even when $P$ and $L$ never co-occur during training. It also persists without denoising noise and with the decoder frozen at the true bases (Table~\ref{tab:truth-start}). In the latter case, the encoder often selects the block of $P$ when $L$ is active, reducing the validation error to 4.26. Thus, merging can happen from encoder training alone, even when the true dictionary is given. Experiment~6 examines how conditioning and active block selection affect this behavior.

\subsection{Experiment 2: Three lines}

The second experiment has three lines $L_1,L_2,L_3\subset \mathbb R^n$. The first two lines $L_1$ and $L_2$ meet orthogonally. The third line $L_3$ has an angle $\theta$ towards the plane spanned by $L_1$ and $L_2$. The condition number of the three lines is $\kappa = (1-\cos(\theta))^{-1/2}$, and we vary $\theta$ to get $1\leq \kappa\leq 20$. 

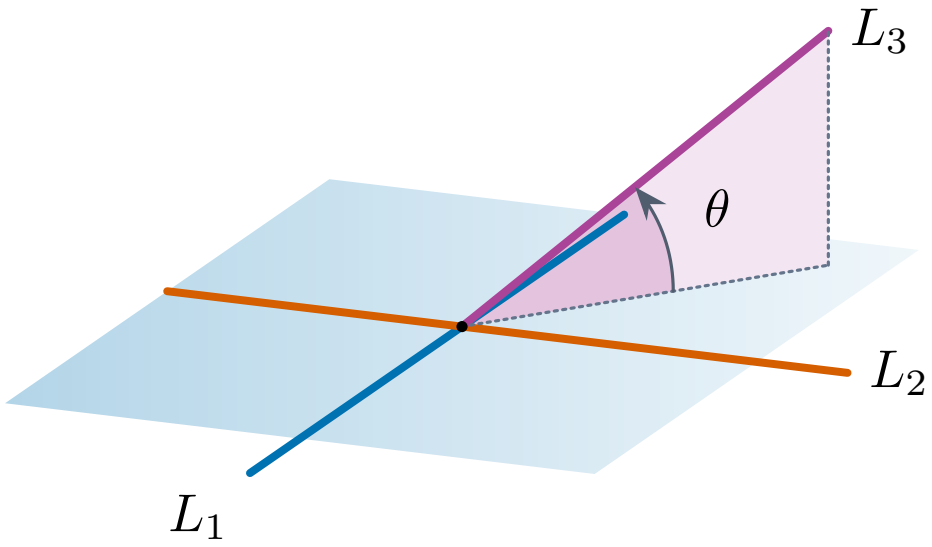
\begin{figure}[!htbp]
\centering
\begin{tikzpicture}[x={(-0.55cm,-0.38cm)}, y={(1cm,-0.12cm)}, z={(0cm,1cm)}, scale=1.5, figstyle]
  \shade[left color=figblue!30, right color=figblue!6] (-1.3,-1.3,0) -- (1.3,-1.3,0) -- (1.3,1.3,0) -- (-1.3,1.3,0) -- cycle;
  \fill[figpurple!14] (0,0,0) -- (-1.8*0.579,1.8*0.579,0) -- (-1.8*0.579,1.8*0.579,1.8*0.574) -- cycle;
  \fill[figpurple!32] (0,0,0) -- plot[domain=0:35, samples=20] ({-0.85*cos(\x)*0.707},{0.85*cos(\x)*0.707},{0.85*sin(\x)}) -- cycle;
  \draw[figline=figblue] (-1.3,0,0) -- (1.7,0,0) node[below left] {$L_1$};
  \draw[figline=figred] (0,-1.3,0) -- (0,1.7,0) node[right] {$L_2$};
  \draw[figline=figpurple] (0,0,0) -- (-1.8*0.579,1.8*0.579,1.8*0.574) node[right] {$L_3$};
  \draw[fighelper] (0,0,0) -- (-1.8*0.579,1.8*0.579,0);
  \draw[fighelper] (-1.8*0.579,1.8*0.579,0) -- (-1.8*0.579,1.8*0.579,1.8*0.574);
  \draw[figarc, ->] plot[domain=0:35, samples=20] ({-0.85*cos(\x)*0.707},{0.85*cos(\x)*0.707},{0.85*sin(\x)});
  \node at ({-1.08*cos(18)*0.707},{1.08*cos(18)*0.707},{1.08*sin(18)}) {$\theta$};
  \fill (0,0,0) circle (0.7pt);
\end{tikzpicture}
\caption{Experiment 2: two orthogonal lines $L_1,L_2$ and a third line $L_3$ at angle $\theta$ to the plane they span.}
\label{fig:three-lines}
\end{figure}

At $\kappa=1$, the Vanilla BSF, SASA, the TopK SAE, clustering and the Grassmannian BSF are correct in all runs, while the Group Lasso BSF is mostly not (Table~\ref{tab:exp2}). From $\kappa=3$ on, each of them is correct in at most 1 of 6 runs, and two of the lines are merged in at least 5 of 6. Splitting appears as well for the TopK SAE with $\kappa\geq 3$. Here, splitting means that $L_3$ is not represented by a candidate of its own, but by two candidates, which serve $L_1$ and $L_2$.
The reported condition number stays small while the true one grows.

Unlike Experiment 1, all three features are one dimensional. Moreover, the pairwise cosine similarities are bounded by $\cos(\frac{\pi}{4}) = 1 / \sqrt{2}$, even as the joint condition number tends to infinity. Nevertheless, feature recovery fails as $\kappa$ increases. This illustrates that pairwise similarity alone does not capture the geometric difficulties of feature recovery.

\subsection{Experiment 3: Two planes}

The third experiment considers two planes $P_1, P_2\subset \mathbb R^4$. They are constructed as follows. Take three pairwise orthogonal lines $L_1,L_2,L_3$, and take a fourth line $L_4$ that is orthogonal to $L_2,L_3$ but has angle $\theta$ to $L_1$. Then set 
$$P_1 = L_1+L_2,\qquad P_2 = L_3 + L_4.$$
This way, the principal angles between $P_1$ and $P_2$ are $\theta$ and $\frac{\pi}{2}$. The condition number is again a function of $\theta$. We vary $\theta$ to get $1\leq \kappa\leq 20$. 

At $\kappa=1$, the Vanilla BSF, SASA and the TopK SAE are mostly correct, while clustering splits in every run, and the Grassmannian and Group Lasso BSFs are mostly not correct either (Table~\ref{tab:exp3}). For $\kappa\geq 5$, none of the former three is correct in any run. The typical error here is splitting in at least 5 of 6 runs. Here, splitting means that a direction of one plane is represented outside of its own block, by a candidate that also serves the other plane. On the other hand, merging means that this shared candidate is the best one for both planes. 
The reported condition number is below the true one for $\kappa = 10$ and far below it for $\kappa=20$.

\subsection{Experiment 4: A configuration of groups that almost share lines}

The fourth experiment has features of different shapes in $\mathbb R^{128}$. We consider 105 line segments and 57 curved features, namely circles, discs, spheres, tori, M\"obius strips, swiss rolls, helices, astroids and the boundaries of the elliptope of $3\times 3$ correlation matrices. Notice that the latter two are semi-algebraic sets with singularities. Each shape is first given in $\mathbb R^k$ with $k\leq 3$, then centered and scaled such that its points have root mean square norm $1$. It is placed in $\mathbb R^{128}$ by a random linear map with orthonormal columns and shifted by a small random vector (entries of standard deviation $0.01$). 
To generate a data point we choose 10 of the 162 features uniformly at random, draw a random point on each of them, and add these points and noise of standard deviation $0.01$. We train on $25\,000$ data points. 

In the \textsc{easy} version all features are placed independently. In the \textsc{hard} version we form 4 groups of 5 curved features and one segment each, such that one direction of every member is within angle $0.01$ of a line common to the group. Two members of a group then have $\kappa\approx 100$. All block methods use 300 blocks of dimension 2, of which 10 are active, and the SAE uses 600 directions, of which 20 are active. Learning rates are chosen on the easy version.

The outcome of the experiments in Table \ref{tab:exp4} shows that all methods exhibit a bias towards recovering well-conditioned feature arrangements.  In particular, we observe several false splits. This suggests that a shared abstraction discovered by interpretability algorithms could be a surrogate for two distinct, nearly intersecting semantic spaces, and that conditioning may play a role in why this happens.

\subsection{Experiment 5: Feature splitting, condition and dictionary size}

Templeton et al.~\cite{Templeton2024} observe feature splitting when the dictionary grows. Our other experiments vary the condition number. Here we vary both independently, to test whether the two effects are related. We train SAEs on data from the configurations of three lines and of two planes above. We vary $\theta$ to get $1\leq \kappa\leq 20$, and the size of the dictionary from the smallest size that can represent the data up to a large multiple of it. For each run we count the errors as above.

The case $\kappa = 1$ is the control. A large dictionary may split features even when they are perfectly conditioned. For instance, an SAE needs several directions to cover a plane. An effect of conditioning is therefore a \emph{difference} to this baseline. If, at equal dictionary size, SAEs split more or differently as $\kappa$ grows, this supports the hypothesis that part of the splitting observed in large models is related to condition.

We use dictionaries of 128 to 1024 directions (Table~\ref{tab:exp5}). At $\kappa=1$, all runs are correct for every size. For $\kappa\geq 3$, no run is correct for any size. So at equal dictionary size, the SAE splits differently as $\kappa$ grows: a direction becomes shared between features. A larger dictionary does not remove this. For the two planes, for instance, at $\kappa\geq 5$ the SAE uses three directions for the four dimensions, independently of the size of the dictionary.
At $\kappa=2$ and $3$, it sometimes uses five directions. These are nearly linearly dependent, which explains the values of $\kappa$ above $10$ in Table~\ref{tab:exp5}.
We do not observe errors that increase with the size of the dictionary, which is how Templeton et al.\ observe feature splitting. Our experiment therefore connects splitting to condition, but not to the dictionary size.

\subsection{Experiment 6: Conditioning and the reconstruction loss}
\label{sec:exp6}

Theorem~\ref{thm:implicit_penalty} in Appendix~\ref{app:loss} provides a condition-dependent lower bound on the noise term of the reconstruction loss for a simplified linear featurizer. Under the assumptions of the theorem, this lower bound cannot be reduced by improving the encoder. It arises from the geometry of the feature arrangement. We examine this connection in the setting of Experiment~1. With prescribed active supports, we compare optimized encoders on the true arrangement, tilted arrangements with smaller condition numbers, and a merged arrangement. At large condition numbers, tilting or merging the features reduces the reconstruction loss.

Changing the arrangement is not the only way to reduce the loss. With the decoder fixed at the truth and the active blocks given, an unconstrained encoder reduces the mean loss from $10.87$ to $1.92$ at $\kappa=20$ (data with no co-activation of $P$ and $L$). Its decoder blocks are correct, but it no longer returns the true contributions of $P$ and $L$. Thus, poor conditioning makes the recovery of the true contributions expensive, and a featurizer avoids this cost either by changing the arrangement or by giving up the correct contributions. When the featurizer selects its own active blocks, with TopK or threshold selection, it merges $P$ and $L$.

In this setting, poor conditioning alone does not determine whether features merge. The choice of encoder and the selection of active blocks also matter. Details are given in Appendix~\ref{app:exp6}.

\bigskip
\section{One way out: nonlinear features}
\label{sec:nonlinear}
So far, features have been considered as linear subspaces, and the condition number depended only on these spaces. Often, however, feature contributions are believed to lie on curved sets within their linear spans, such as circles~\cite{Engels2025, Fel2026}. 

The theory of~\cite{BV2016} covers this case. For $x = p_1+\cdots+p_b$ with $p_i$ on a manifold $M_i$, the columns of the matrices $U_i$ in the formula \eqref{formula_kappa} are an orthonormal basis of the tangent spaces of $M_i$ at $p_i$. This is consistent with the case of linear spaces: If $B$ is linear and $p\in B$, then the tangent space of $B$ at~$p$ is always $B$, independent of $p$. Consequently, in the case of manifolds the condition number then depends on the points, and moreover it is never larger than the one of linear spaces containing the manifolds.

In the following, we denote by $\kappa_{\mathrm{man}}$ the condition number for arrangements of manifolds, and by $\kappa_{\mathrm{lin}}$ the condition number of the corresponding linear spans of these manifolds.

\begin{figure}[!htbp]
\centering
\begin{tikzpicture}[x={(-0.55cm,-0.38cm)}, y={(1cm,-0.12cm)}, z={(0cm,1cm)}, scale=1.5, figstyle]
  \fill[figplane=figred] (-1.35,0,0) -- (-1.35,0,-1.35) -- (1.35,0,-1.35) -- (1.35,0,0);
  \draw[figline=figred] plot[domain=180:360, samples=60] ({cos(\x)},0,{sin(\x)});
  \fill[figplane=figblue, fill opacity=0.8] (-1.35,-1.35,0) -- (1.35,-1.35,0) -- (1.35,1.35,0) -- (-1.35,1.35,0) -- cycle;
  \draw[figline=figblue] plot[domain=0:360, samples=90] ({cos(\x)},{sin(\x)},0);
  \fill[figplane=figred, fill opacity=0.6] (-1.35,0,0) -- (-1.35,0,1.35) -- (1.35,0,1.35) -- (1.35,0,0);
  \draw[figline=figred] plot[domain=0:180, samples=60] ({cos(\x)},0,{sin(\x)});
  \draw[figline=figgray] (-1.35,0,0) -- (1.35,0,0);
  \draw[figvector=figblue] (1,0,0) -- (1,0.75,0) node[right] {$v_1$};
  \draw[figvector=figred] (0,0,1) -- (-0.75,0,1) node[below right] {$v_2$};
  \fill (1,0,0) circle (1.1pt) node[above left] {$p_1$};
  \fill (0,0,1) circle (1.1pt) node[above left] {$p_2$};
  \node at (1.05,-1.05,0) {$P_1$};
  \node at (-1.12,0,1.2) {$P_2$};
  \node at (-0.58,1.07,0) {$C_1$};
  \node at (0.9,0,1.05) {$C_2$};
\end{tikzpicture}
\caption{Two planes $P_1,P_2$ in $\mathbb R^3$ that meet orthogonally in a line, containing circles $C_1\subset P_1$ and $C_2\subset P_2$. At the points $p_1, p_2$ the tangent vectors $v_1, v_2$ are orthogonal, so $\kappa = 1$.}
\label{fig:two-circles}
\end{figure}
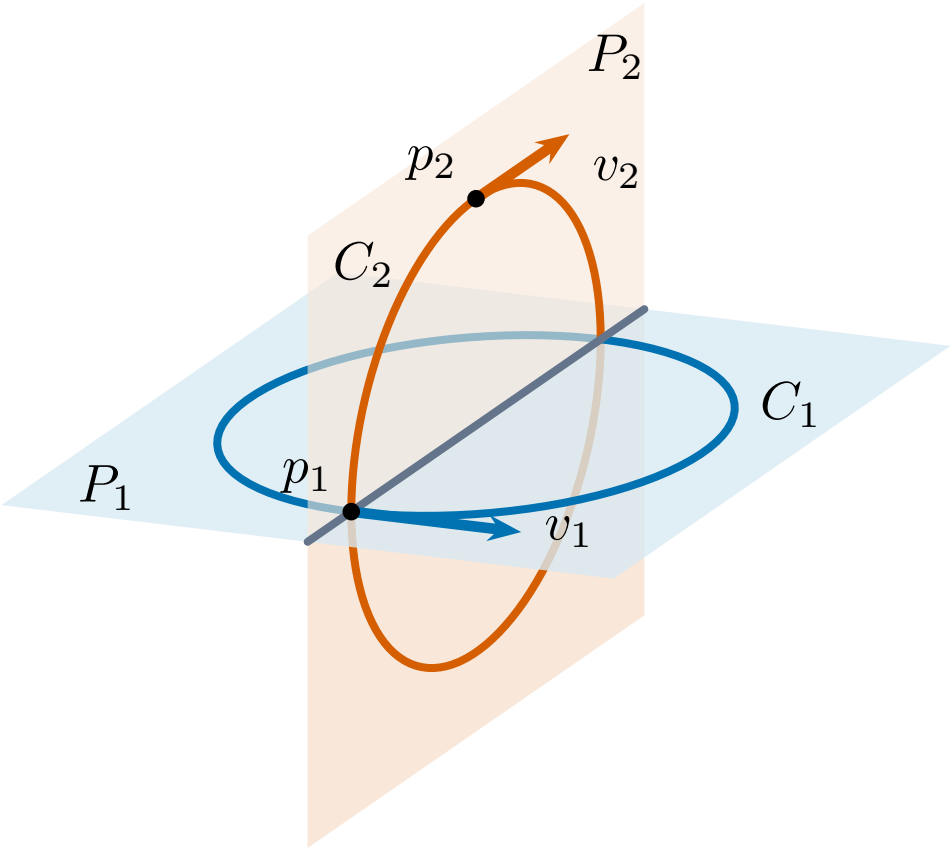

We always have $\kappa_{\mathrm{man}}\leq \kappa_{\mathrm{lin}}$, but the difference between $\kappa_{\mathrm{man}}$ and $\kappa_{\mathrm{lin}}$ can be as extreme as possible. Here is an example. Let $P_1, P_2\subset\mathbb R^3$ be two planes that meet orthogonally in a line; see Figure \ref{fig:two-circles}. Since $\dim P_1+\dim P_2 = 4 > 3 = \dim(P_1+P_2)$, we have $\kappa_{\mathrm{lin}}= \infty$ everywhere. On the other hand, let $p_i$ lie on the unit circle $C_i\subset P_i$, say
$$p_1 = (\cos s, \sin s, 0),\qquad p_2 = (\cos t, 0, \sin t).$$

The unit tangent vectors $v_1 = (-\sin s, \cos s, 0)$ and $v_2 = (-\sin t, 0, \cos t)$ have inner product $\sin s\,\sin t$, so that by \eqref{kappa-for-two}
$$\kappa_{\mathrm{man}}  = \frac{1}{\sqrt{1-\vert\sin s\cdot \sin t\vert}}.$$
If the tangent vectors are orthogonal, as in Figure~\ref{fig:two-circles}, then $\kappa_{\mathrm{man}} = 1$: the best possible value. The problem is ill-posed only if both tangent vectors are parallel to the common line, that is, if we have $\vert\sin s\vert = \vert\sin t\vert = 1$. Sampling uniformly distributed $s$ and $t$, $\kappa_{\mathrm{man}}\leq 2$ for $83\%$ of the points.

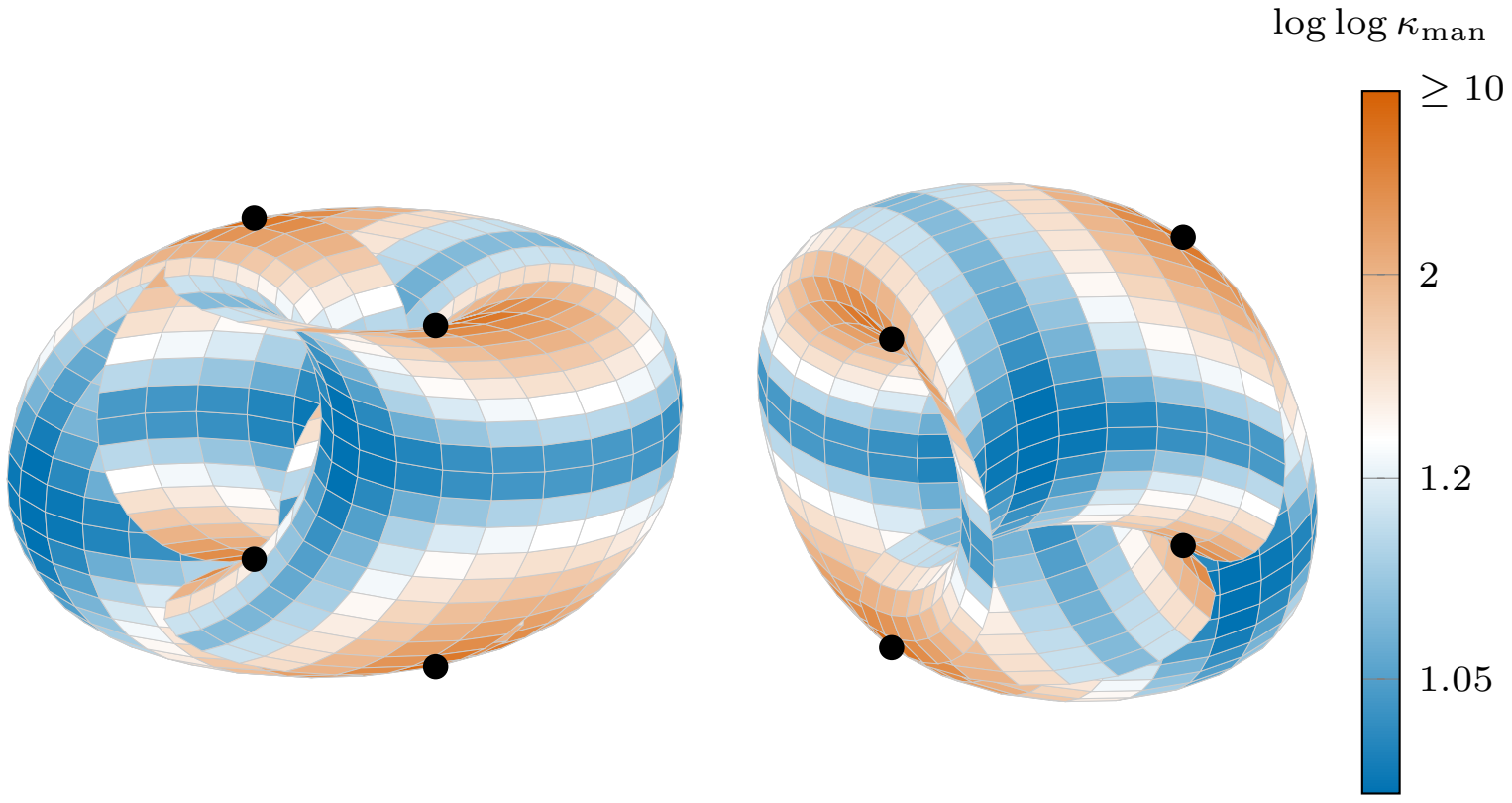
\begin{figure}[!htbp]
\centering
\pgfplotsset{
  kappaaxis/.style={width=8.2cm, height=8.2cm, axis equal image, axis lines=none, clip=false,
    xmin=-2, xmax=2, ymin=-1, ymax=1, zmin=-1, zmax=1,
    colormap={bluered}{color=(figblue) color=(white) color=(figred)}, point meta min=-2, point meta max=0},
  kappasheet/.style={surf, shader=faceted, faceted color=black!20, z buffer=sort, line width=0.1pt,
    samples=12, samples y=21, domain=-90:90, y domain=-90:90,
    point meta={max(-2, min(0, log10(max(0.0001, -0.5*log10(max(1-abs(y*z), 0.000001))))))}}}
\newcommand{\kappaplot}[3]{%
\begin{tikzpicture}[baseline=(ax.center)]
\begin{axis}[kappaaxis, name=ax, view={#1}{#2}, #3]
  \addplot3[kappasheet] ({ cos(x)+cos(y)}, {sin(x)}, {sin(y)});
  \addplot3[kappasheet] ({-cos(x)-cos(y)}, {sin(x)}, {sin(y)});
  \addplot3[kappasheet] ({ cos(x)-cos(y)}, {sin(x)}, {sin(y)});
  \addplot3[kappasheet] ({-cos(x)+cos(y)}, {sin(x)}, {sin(y)});
  \addplot3[only marks, mark=*, mark size=2.2pt, black, point meta=0] coordinates {(0,1,1) (0,1,-1) (0,-1,1) (0,-1,-1)};
\end{axis}
\end{tikzpicture}}
\kappaplot{-30}{20}{}\hspace{0.5cm}\kappaplot{55}{30}{colorbar, colorbar style={width=2.5mm, ytick={-1.6741,-1.1014,-0.5214,0}, yticklabels={$1.05$,$1.2$,$2$,$\geq 10$}, tick label style={font=\scriptsize}, title={\scriptsize $\log\log\kappa_{\mathrm{man}}$}}}
\caption{The join of the two circles from Figure~\ref{fig:two-circles} is the algebraic surface \cite{mag} given by the polynomial equation $(x^2 + y^2 + z^2 -2)^2 - 4(1-x^2)(1-z^2)=0$. The plot shows the join shaded by the log-log condition number $\log\log \kappa_{\mathrm{man}}$. The condition number equals $1$ on the blue curves and it grows towards the ill-posed points where $\kappa_{\mathrm{man}} = \infty$ (black dots).}
\label{fig:two-circles-kappa}
\end{figure}

Knowing that features are circles therefore turns a problem that is ill-posed everywhere into one that is well-conditioned at most points. This suggests that feature discovery methods which learn the nonlinear shape of features, and not only their linear span, could avoid the bias discussed above. We emphasize that this is a statement about the decomposition problem for given circles. Whether an algorithm can learn the circles from data is a separate question for future work.

Theorem~\ref{ref_thm1} says that for nonlinear features the decomposition is unique for generic embeddings as long as the sum of their dimensions is less than the ambient dimension, even when their linear spans overlap. The condition number measures how stable that unique decomposition is. Hence, this mathematical result complements the theory of condition. One covers existence and uniqueness, while the other covers sensitivity. 

\FloatBarrier
\section{Discussion}
Previous studies have related feature splitting and merging to sparsity constraints, feature dependencies and dictionary capacity~\cite{Templeton2024,ChaninAbsorption2025,ChaninHedging2025,Dorrell2026}. Our experiments suggest that the geometric arrangement of the generating features also matters. Keeping the distribution of active sets fixed, we observed different patterns of splitting and merging as the condition number~\cite{BV2016} of the configurations changed.

Even when a decomposition is unique, recovering the true contributions may be suboptimal for the learning objective. For a simplified linear encoder, we show that a better-conditioned arrangement can achieve a smaller expected loss if the reduction in noise amplification outweighs the increase in fitting error (see Theorem \ref{thm:implicit_penalty} in the Appendix). Theorem~\ref{thm:implicit_penalty} quantifies the amplification of additive noise under consistency. In Experiment~6, a much larger part of the reconstruction loss comes from the other active features. 
The theorem identifies a cost associated with separating poorly conditioned feature arrangements, but does not predict which arrangement a trained featurizer will recover.

This raises a question for mechanistic interpretability. If feature discovery algorithms favor well-conditioned arrangements, poorly conditioned configurations may be systematically underrepresented in learned dictionaries. In particular, a direction shared by several concepts may arise from approximating distinct features whose linear spans nearly intersect.

\section{Limitations and future directions}
Our experiments use synthetic sums with known supports at evaluation. The frequency of these errors in trained networks remains unknown. We leave this for future research.

Our theoretical analysis concerns the conditioning of individual decompositions for a given dictionary and, in the case of the loss, a simplified encoder. How the conditioning of individual decompositions relates to the identifiability and stability of learning the underlying dictionary remains an open question. 

Finally, our results on nonlinear features suggest that learning their intrinsic geometry could improve the conditioning of their decompositions. Two natural questions arise here. How much of this improvement can be kept when the manifolds themselves must be learned from data? How can those manifolds be learned from data in the first place?

\section{Conclusion}
We return to the question we asked in the title. Are feature discovery algorithms geometrically biased? Our experiments suggest that several widely used algorithms favor well-conditioned feature arrangements. Even when the underlying decomposition is unique, feature splitting and merging can yield substantially better-conditioned arrangements. We further showed that replacing nonlinear features by their linear spans can turn a well-conditioned decomposition into an ill-posed one. This provides a mathematical motivation for learning the nonlinear geometry of features.

\bigskip

\section*{Declarations}
\paragraph{Funding.} The authors were supported by DFG, German Research Foundation -- Projektnummer 445466444.

\bigskip

\bibliographystyle{plainnat}
\bibliography{literature}

\newpage
\appendix
\section{Appendix}

This appendix collects supporting results. Section~\ref{app:neural-geometry} describes the setting of features and feature discovery, and the origin of their geometries. Section~\ref{app:identifiability} proves that decompositions into feature contributions are generically unique. Section~\ref{app:loss} relates the reconstruction loss to the condition number. Section~\ref{app:exp6} examines the cost of consistency (in the sense of Theorem \ref{thm:implicit_penalty}) and the role of active block selection in the setting of Experiment~1. Section~\ref{app:experimental-results} gives the full experimental results.

Much of the existing work on feature splitting, merging and absorption is empirical. It observes these phenomena in trained models or in synthetic data and explains them through properties of the training objective~\cite{Templeton2024,ChaninAbsorption2025,ChaninHedging2025}. By contrast, our approach is geometric. We describe a feature arrangement as a configuration of subspaces, measure how well it can be decomposed by its condition number, and use this quantity to design the experiments. Our experiments are empirical as well, but they are organized around a mathematical quantity, and the results in Sections~\ref{app:identifiability} and~\ref{app:loss} make the connection to it precise in simplified settings.

\subsection{Neural representations and feature discovery}
\label{app:neural-geometry}

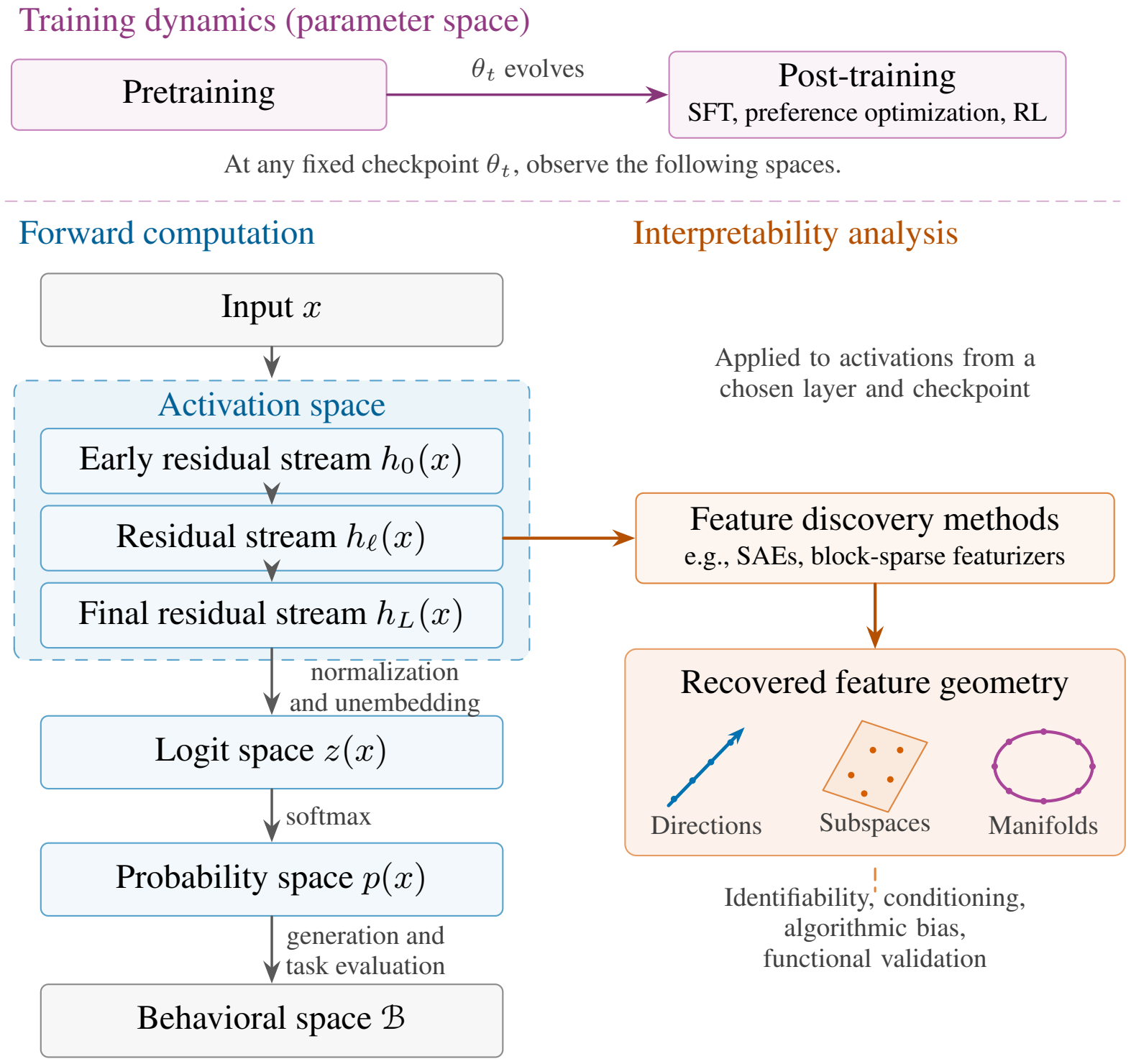
\begin{figure}[htbp]
\centering
\begin{tikzpicture}[figstyle, x=1cm, y=1cm,
  font=\small,
  ngbox/.style={draw=figblue!65, fill=figblue!5, rounded corners=2pt,
    minimum width=4.25cm, minimum height=0.67cm, align=center, inner sep=4pt},
  ngstage/.style={draw=figpurple!65, fill=figpurple!6, rounded corners=2pt,
    minimum width=3.45cm, minimum height=0.65cm, align=center, inner sep=3pt},
  ngarrow/.style={-{Stealth[length=2.1mm]}, draw=black!65, line width=0.65pt},
  nganalysis/.style={-{Stealth[length=2.1mm]}, draw=figred!85!black,
    line width=0.8pt},
  ngnote/.style={font=\scriptsize, align=center, text=black!75}]

  \node[font=\small, anchor=west, text=figpurple!85!black]
    at (0,0.66) {Training dynamics (parameter space)};
  \node[ngstage] (pre) at (1.78,0) {Pretraining};
  \node[ngstage, minimum width=3.65cm] (post) at (7.93,0)
    {Post-training\\[-1pt]{\scriptsize SFT, preference optimization, RL}};
  \draw[ngarrow, draw=figpurple!80!black] (pre) --
    node[above, ngnote] {$\theta_{t}$ evolves} (post);
  \node[ngnote] at (4.85,-0.66)
    {At any fixed checkpoint $\theta_t$, observe the following spaces.};
  \draw[draw=figpurple!40, densely dashed] (0,-0.98) -- (10.25,-0.98);

  \node[font=\small, anchor=west, text=figblue!85!black]
    at (0,-1.30) {Forward computation};
  \node[ngbox, draw=black!45, fill=black!3] (input) at (2.45,-1.98)
    {Input $x$};

  \fill[figblue!8, rounded corners=3pt]
    (0.08,-5.20) rectangle (4.82,-2.63);
  \draw[figblue!65, dashed, rounded corners=3pt]
    (0.08,-5.20) rectangle (4.82,-2.63);
  \node[font=\small, text=figblue!85!black] at (2.45,-2.88)
    {Activation space};
  \node[ngbox, minimum height=0.48cm] (h0) at (2.45,-3.37)
    {Early residual stream $h_0(x)$};
  \node[ngbox, minimum height=0.48cm] (hl) at (2.45,-4.08)
    {Residual stream $h_\ell(x)$};
  \node[ngbox, minimum height=0.48cm] (hL) at (2.45,-4.79)
    {Final residual stream $h_L(x)$};
  \draw[ngarrow] (input) -- (2.45,-2.61);
  \draw[ngarrow] (h0) -- (hl);
  \draw[ngarrow] (hl) -- (hL);

  \node[ngbox] (logits) at (2.45,-6.05) {Logit space $z(x)$};
  \node[ngbox] (prob) at (2.45,-7.22) {Probability space $p(x)$};
  \node[ngbox, draw=black!45, fill=black!3] (beh) at (2.45,-8.52)
    {Behavioral space $\mathcal B$};
  \draw[ngarrow] (hL) -- node[right, ngnote, xshift=1pt, yshift=-2pt]
    {normalization\\and unembedding} (logits);
  \draw[ngarrow] (logits) -- node[right, ngnote] {softmax} (prob);
  \draw[ngarrow] (prob) -- node[right, ngnote]
    {generation and\\task evaluation} (beh);

  \node[font=\small, anchor=west, text=figred!85!black]
    at (5.65,-1.30) {Interpretability analysis};
  \node[draw=figred!75, fill=figred!6, rounded corners=2pt,
    align=center, minimum width=4.4cm, minimum height=0.83cm]
    (method) at (8.0,-4.08)
    {Feature discovery methods\\[-1pt]{\scriptsize e.g., SAEs, block-sparse featurizers}};
  \draw[nganalysis] (hl.east) -- (method.west);
  \node[ngnote, text width=4.2cm] at (8,-2.58)
    {Applied to activations from a chosen layer and checkpoint};

  \fill[figred!8, rounded corners=3pt]
    (5.70,-7.00) rectangle (10.30,-5.10);
  \draw[figred!60, rounded corners=3pt] (5.70,-7.00) rectangle (10.30,-5.10);
  \draw[nganalysis] (method.south) -- (8,-5.10);
  \node[font=\footnotesize] at (8,-5.43) {Recovered feature geometry};
  \begin{scope}[shift={(6.45,-6.18)}]
    \draw[figblue, line width=0.9pt, -{Stealth[length=1.6mm]}] (-0.35,-0.36)--(0.35,0.36);
    \foreach \t in {-0.3,-0.13,0.04,0.22} {\fill[figblue] (\t,\t) circle (0.85pt);}
  \end{scope}
  \begin{scope}[shift={(8,-6.18)}]
    \fill[figred!13] (-0.48,-0.22)--(0.12,-0.42)--(0.48,0.22)--(-0.12,0.42)--cycle;
    \draw[figred!75] (-0.48,-0.22)--(0.12,-0.42)--(0.48,0.22)--(-0.12,0.42)--cycle;
    \foreach \p in {(-.22,-.08),(-.02,.15),(.14,-.12),(.23,.15),(-.10,-.25)} {\fill[figred] \p circle (0.85pt);}
  \end{scope}
  \begin{scope}[shift={(9.55,-6.18)}]
    \draw[figpurple, line width=0.8pt] (0,0) ellipse (0.45 and 0.32);
    \foreach \a in {0,45,...,315} {\fill[figpurple] ({0.45*cos(\a)},{0.32*sin(\a)}) circle (0.85pt);}
  \end{scope}
  \node[ngnote] at (6.45,-6.72) {Directions};
  \node[ngnote] at (8,-6.72) {Subspaces};
  \node[ngnote] at (9.55,-6.72) {Manifolds};
  \node[ngnote, text width=4.4cm] at (8,-7.66)
    {Identifiability, conditioning,\\algorithmic bias,\\functional validation};
  \draw[figred!75, line width=0.6pt, densely dashed] (8,-7.12)--(8,-7.33);
\end{tikzpicture}
\caption{Feature discovery in the context of a language model. The left panel illustrates the forward computation at a fixed checkpoint. The right panel shows how feature discovery methods analyze activations at a chosen layer. Our study concerns the relationship between the geometry of the generating features and that of the recovered features, using synthetic observations.}
\label{fig:neural-geometry}
\end{figure}

The geometry of neural representations can be studied at different stages of training and in different observation spaces. Figure~\ref{fig:neural-geometry} illustrates these distinctions for a language model and indicates where feature discovery enters our analysis. 

\paragraph{Neural representations.}
Let $\theta_t$ denote the parameters of a neural network at training step $t$. For an input $x$, let $h_\ell(x;\theta_t)\in\mathbb R^{d_\ell}$ denote its activation at layer $\ell$ and a fixed token position. During training, changes in $\theta_t$ can change the geometric arrangement of these activations.

At a fixed checkpoint, the remaining layers map the activations to logits $z(x)\in\mathbb R^{|\mathcal V|}$, where $\mathcal V$ denotes the vocabulary. The softmax map then yields a probability distribution over the vocabulary.
These maps do not necessarily have to preserve distances, angles or linear dependence. Consequently, the geometry observed in one space may differ from that observed in another.

\paragraph{Feature discovery.}
For a fixed layer $\ell$ and checkpoint $\theta_t$, consider a collection $$\mathcal X_{\ell,t}
=
\{h_\ell(x_j;\theta_t)\}_{j=1}^{N}$$ of activations.
A feature discovery algorithm takes these observations as input and estimates a dictionary of features together with their contributions to individual observations. 

Under an additive model of superposition~\cite{Elhage2022,bricken2023monosemanticity}, an activation $h$ is represented as 
$h=\sum_{i\in S} h_i+\varepsilon,$
where $S$ indexes the active features and $\varepsilon$ stands for noise or approximation error. Different methods impose different geometric constraints on the contributions $h_i$. An SAE represents each contribution along a learned direction~\cite{bricken2023monosemanticity,huben2024sparse}, whereas block-sparse featurizers~\cite{Fel2026} and subspace-aware SAEs~\cite{Dalili2026} allow contributions in multidimensional linear subspaces. More generally, feature contributions may exhibit nonlinear geometric structures within these subspaces, such as circles~\cite{Engels2025,Fel2026}. Motivated by these observations and by the discussion in Section \ref{sec:nonlinear} we also consider decompositions in which each contribution $h_i$ is constrained to a smooth manifold $M_i$ contained in its linear span.

\FloatBarrier
\bigskip

\subsection{Generic identifiability of feature decompositions}
\label{app:identifiability}

A basic mathematical question underlying the superposition hypothesis is whether the active features and their individual contributions can be uniquely determined from an observation $x$, even when the number of features exceeds the ambient dimension. If $x$ admits several decompositions, attributing its individual contributions to the underlying features becomes ambiguous without additional information.

The theorem below shows that, for a given dictionary of generically embedded smooth manifolds, such ambiguity can be avoided almost everywhere, independently of the total number of features stored in superposition. As soon as the active features have total dimension below latent space dimension~$n$, the contributions and the set of active blocks are determined by $x$ among all other arrangements of total dimension below $n$ that do not contain the set of active blocks. 
For nonlinear features this holds even when the total dimension of their linear spans is bigger than $n$. Thus, superposition itself is not an obstacle to the unique recovery of individual feature contributions in principle. This leaves the question studied in this paper how the conditioning of these decompositions affects the features recovered by discovery algorithms.

\begin{theorem}[Fundamental Theorem for Feature Superposition]\label{ref_thm1}
Consider a dictionary of smooth embedded manifolds $M_i\subset \mathbb R^{m_i}$ without boundary and of dimension at least one, $1\leq i\leq G$. Suppose that they are embedded in latent space $\mathbb R^n$ by linear maps $A_i \in\mathbb R^{n\times m_i}$. Fix a subset $S\subseteq \{1,\ldots,G\}$ indexing the active blocks, and set $r_S:=\sum_{i\in S}\dim M_i$, and assume $r_S<n$. For almost all choices of the $A_i$ the following holds.
\begin{enumerate}
\item The join decomposition problem for the arrangement $A_iM_i, i\in S,$ is generically identifiable, meaning that for almost all $\mathbf z\in\prod_{i\in S}M_i$ the point $x=\sum_{i\in S}A_iz_i$ has a unique decomposition.
\item For any other arrangement of active blocks $S'\subseteq \{1,\ldots,G\}$ with $S\not\subseteq S'$ and $r_{S'} < n$, almost all $x=\sum_{i\in S}A_iz_i$, $\mathbf z\in\prod_{i\in S}M_i$, are not in the join indexed by $S'$. This holds in particular for all $S'\neq S$ with $r_{S'}\leq r_{S}$. That is, the active blocks $S$ are identifiable from $x$ among all arrangements of at most the same dimension. 
\end{enumerate} 
\end{theorem}
We prove Theorem \ref{ref_thm1} below.

For dictionaries of lines, Garfinkle and Hillar~\cite{Garfinkle2019} show that for almost all dictionaries and sparse codes with $n\geq 2s$, where $s$ is the sparsity, sufficiently many data points determine the dictionary up to permutation and scaling. Theorem~\ref{ref_thm1} is complementary: for manifolds of arbitrary dimension and a given dictionary, it shows that the active features and the decomposition of a point are generically determined. They also show that their uniqueness result is stable under noise. This is a statement about exact solutions of the sparse coding problem. Our experiments are again complementary: they suggest that the algorithms used in practice can fail already when the condition number $\kappa$ is moderate.

Theorem \ref{ref_thm1} is stronger for nonlinear features than for their linear spans. The assumption $r_S<n$ involves the dimension of the manifolds $M_i$, and a nonlinear manifold has a smaller dimension than its linear span. For example, two circles in $\mathbb R^3$ have $r_S=2<3$, while the two planes they span have total dimension $4>3$. The difference can be extreme: the moment curve $t\mapsto(t,t^2,\ldots,t^m)$ has dimension $1$ but spans~$\mathbb R^m$. This is yet another argument for using nonlinear features if possible and feasible.

\begin{proof}[Proof of Theorem \ref{ref_thm1}]
Denote $A:=\prod_{i\in S}\mathbb R^{n\times m_i}$, $B:=\prod_{i\in S} M_i$, and $$\Delta:=\{(\mathbf z,\mathbf z') \in B\times B \mid \mathbf z = \mathbf z'\}.$$ Since $\Delta$ is closed, $(B\times B)\setminus\Delta$ is open in $B\times B$ and hence a manifold. Consider the smooth map
$$F:A\times \big((B\times B)\setminus \Delta\big) \to \mathbb R^n, (\mathbf A, \mathbf z, \mathbf z')\mapsto \sum_{i\in S}A_iz_i - \sum_{i\in S}A_iz_i',$$
where $\mathbf A = (A_i)_{i\in S}$ and likewise for $\mathbf z$ and $\mathbf z'$. Fix $\mathbf u:=(\mathbf A, \mathbf z, \mathbf z')$ with $F(\mathbf u)=0$. Since $\mathbf z\neq \mathbf z'$ there is an index $i$ such that $z_i\neq z_i'$. 
The derivative of $F$ at $\mathbf u$ then satisfies 
$$\mathrm d F(\mathbf u)(0,\ldots,\dot A_i,0, \ldots, 0) = \dot A_i (z_i-z_i').$$
Since $z_i-z_i'\neq 0$, this shows that $\mathrm d F(\mathbf u)$ is surjective. Hence $0$ is a regular value of $F$. The parametric transversality theorem (see, e.g., \cite[Chapter 3]{Hirsch1976}) implies that $0$ is a regular value of $f_{\mathbf A} := F(\mathbf A, \cdot, \cdot)$ for almost all $\mathbf A$. In this case, the zero set of $f_{\mathbf A}$ is a submanifold of $(B\times B)\setminus \Delta$ of dimension $2r_S - n < r_S$. The projection onto the first factor is a smooth map from a manifold of dimension less than $r_S$ to $B$, so its image is a measure zero set in $B$ by Sard's lemma. This implies that for almost all $\mathbf z\in B$ the point $x=\sum_{i\in S}A_iz_i$ has the unique decomposition $\mathbf z$.

The proof of the second part works similarly. Here, we additionally denote $A':=\prod_{i\in S\cup S'}\mathbb R^{n\times m_i}$, and $B':=\prod_{i\in S'} M_i$. Moreover, set $\Delta':=\{\mathbf z\in B\mid \exists i\in S\setminus S': z_i= 0\}$, which is a measure zero set in $B$ because $\dim M_i\geq 1$. Then $B\setminus \Delta'$ is open and hence a manifold. Take the smooth map
$$H:A'\times (B\setminus\Delta')\times B', (\mathbf A, \mathbf z, \mathbf z')\mapsto \sum_{i\in S}A_iz_i - \sum_{i\in S'}A_iz_i'.$$
Fix again $\mathbf u:=(\mathbf A, \mathbf z, \mathbf z')$  with $H(\mathbf u)=0$ and an index $i\in S\setminus S'$.
The derivative of $H$ at $\mathbf u$ then satisfies 
$$\mathrm d H(\mathbf u)(0,\ldots,\dot A_i,0, \ldots, 0) = \dot A_i z_i,$$
since $i$ only appears in $S$ but not in $S'$. We have $z_i\neq 0$ by the definition of $\Delta'$, which implies that $\mathrm d H(\mathbf u)$ is surjective. Hence $0$ is a regular value of $H$. The parametric transversality theorem again implies that $0$ is a regular value of $h_{\mathbf A} := H(\mathbf A, \cdot, \cdot)$ for almost all $\mathbf A$, so that the zero set of $h_{\mathbf A}$ is a submanifold of $(B\setminus \Delta')\times B'$ of dimension $r_S + r_{S'} - n < r_S$. The projection onto the first factor is a smooth map from a manifold of dimension less than $r_S$ to $B$, so its image is a measure zero set in $B$ by Sard's lemma. Together with the measure zero set $\Delta'$ this implies that for almost all $\mathbf z\in B$ the point $x=\sum_{i\in S}A_iz_i$ has no decomposition with respect to $S'$. Since there are only finitely many~$S'$, this holds for all of them simultaneously for almost all $\mathbf A$. Hence the active blocks~$S$ of~$x$ are uniquely determined among these arrangements $S'$. Finally, if $S'\neq S$ and $r_{S'}\leq r_S$, then $S\not\subseteq S'$ because every $M_i$ has dimension at least one, and $r_{S'}\leq r_{S}<n$. So these $S'$ are covered by the theorem.
\end{proof}

\bigskip

\subsection{Condition and the reconstruction loss}
\label{app:loss}

The experiments in this paper suggest a connection between arrangements recovered by existing feature discovery algorithms and the condition number $\kappa$ of these arrangements. In this section we state and prove a mathematical theorem that makes this connection concrete under a few simplifying and idealizing assumptions.

Consider a dictionary of features $B_1,\ldots,B_G\subset\mathbb R^n$, which we assume to be linear. We fix a \emph{configuration} of features, say $B_1,\ldots,B_m$, and call the remaining features the \emph{background}. 
In Experiment~1, for instance, the configuration consists of the plane $P$ and the line $L$, and the background consists of the $64$ random lines and planes. 

We assume that the data under the superposition hypothesis is generated as
$$x=p+\sigma\xi,$$
where $p=\sum_{j\in S_0}p_j$ is the sum of the contributions $p_j\in B_j$ of the randomly chosen active features $S_0\subset\{1,\ldots,G\}$. The noise $\xi$ is assumed to be centered and with unit covariance given $p$:
\begin{equation}\label{ass1}\mathbb E(\xi\mid p)=0,\qquad \mathbb E(\xi\xi^T\mid p)=I_n.
\end{equation}

We assume further that we have a \emph{linear} featurizer for a feature discovery algorithm. Our featurizer uses a dictionary of size $G'$ (which can be different from $G$). Linear here means that our featurizer consists of linear maps $A_1,\ldots,A_{G'}$ and reconstructs $$\hat x=A_S\, x,\qquad A_S:=\sum_{j\in S}A_j,$$
where $S\subseteq \{1,\ldots,G'\}$ indexes the active blocks, and can be different from $S_0$. The maps $A_j$ are fixed and do not depend on $S$.
Each linear map $A_j$ can be seen as the composition of the encoder and decoder of block $j$. Given the active set $S$, Vanilla BSFs and TopK SAEs from the introduction are of this form (ignoring biases).

We assume that $S$ depends on the data only through the signal $p$. In particular, $S$ and $\xi$ are independent given $p$. In practice, the encoder chooses $S$ from the data $x$, so this is an idealization. If we assume that $S$ is not independent from $\xi$ given $p$, then this would introduce a correction term in the formula of Theorem \ref{thm:implicit_penalty}. If we expect that the correlation of $S$ and $\xi$ given $p$ is small, this correction term is small, so that the theorem still serves as an approximation in this case. For simplicity we keep this idealized assumption and leave the general case, as well as the training dynamics, for future work.

As in \eqref{loss}, the corresponding loss is then the mean-squared error
$$\mathcal L(A)=\mathbb E\Vert x-\hat x\Vert^2.$$
The training of the featurizers iteratively updates the dictionary by minimizing this loss. Note that the loss is taken over the whole dictionary, including the background.

The recovered blocks of the linear featurizer are
$$C_j := \operatorname{im}A_j,\qquad 1\leq j\leq G'.$$

The \emph{recovered arrangement} of the configuration consists of $b\geq2$ recovered blocks, say $C_1,\ldots,C_b$, and we set $$K:=\{1,\ldots,b\}.$$ The number $b$ can be different from the number $m$ of true features, because a featurizer can merge or split features. The other recovered blocks form the recovered background. The recovered arrangement has condition number $\kappa_C$, which corresponds to the reported condition number in our experiments. The \emph{true arrangement} $B_1,\ldots,B_m$ has condition number $\kappa$. The data generation depends only on $\kappa$, while the loss depends on the featurizer, and thus on $\kappa_C$.

We denote the active recovered background blocks by 
$$T:=S\setminus K,$$
and the probability that $k$ is the only active block of the recovered arrangement by 
$$\pi_k:=\mathrm{Prob}(S\cap K=\{k\}).$$ 
We assume that $\pi_k>0$ for $k\in K$.

For the statement of the theorem we define
$$V:=\sum_{j\in K}C_j,\qquad W_T:=\sum_{j\in T}C_j,$$
the joins of the recovered blocks and the corresponding background blocks, respectively, and let~$P_{W_T^\perp}$ be the orthogonal projection onto the orthogonal complement of $W_T$. Define the constant
\begin{equation}\label{def_gamma}
\gamma:=\min_{T}\ \min_{v\in V,\,\Vert v\Vert=1}\Vert P_{W_T^\perp}v\Vert\ \in[0,1],
\end{equation}
where $T$ ranges over the active background sets that occur together with a support $S$ such that $\vert S\cap K\vert = 1$. Geometrically, $\gamma$ is the sine of the smallest angle between $V$ and the $W_T$.
Therefore, we have $\gamma>0$ if and only if $V\cap W_T=\{0\}$ for all these $T$. This is a mild assumption, since two subspaces in general position intersect trivially if their dimensions add up to at most $n$. In Experiments 1–3 and 5 we have $n=64$ and $\dim W_T\le8$, so $\gamma>0$ fails only if the join $W_T$ shares a direction with $V$.

\bigskip
\begin{theorem}\label{thm:implicit_penalty}
Let $A$ be a linear featurizer and assume that it is \emph{consistent} on the configuration, that is, for every point $y=y_1+\cdots+y_b$ with $y_k\in C_k$ we have $A_ky = y_k$ for $1\leq k\leq b$.
Let $\kappa_C$ be the condition number of the recovered arrangement $C_1,\ldots,C_b$, and assume $C_k\neq\{0\}$ for $1\leq k\leq b$. Assume $\sigma>0$ and $\gamma>0$. Then $\kappa_C<\infty$ and
$$\mathcal L(A)\ =\mathrm{FE} +\mathrm{NT},\quad \text{ where }\quad \mathrm{FE} = \underbrace{\mathbb E\,\Vert(I-A_S)\,p\Vert^2}_\text{fitting error},\quad \mathrm{NT} = \underbrace{\sigma^2\,\mathbb E\,\Vert I-A_S\Vert_F^2}_\text{noise term}$$
The noise term satisfies
$$\mathrm{NT} \geq\ (\gamma^2\sigma^2\, \min_k\pi_k)\cdot  \kappa_C^2.$$
\end{theorem}
We postpone the proof of the theorem to the end of this section. We first discuss its meaning in the context of this paper. 

In practice, a trained featurizer is at best nearly consistent. The theorem is stable under this relaxation. In the proof, consistency is only used through $A_k|_V=\Pi_k$. If instead $\Vert A_k|_V-\Pi_k\Vert\le\varepsilon$ for all $k$ and $\kappa_C<\infty$ and $\sqrt b\,\varepsilon\le\kappa_C$, the same argument gives $\mathrm{NT}\ge\gamma^2\sigma^2\min_k\pi_k\,(\kappa_C-\sqrt b\,\varepsilon)^2$. 
A featurizer that is close to consistent pays a penalty of at least approximately $\gamma^2\sigma^2\min_k\pi_k\,\kappa_C^2$ for the condition number of its recovered arrangement. The theorem therefore identifies a mechanism rather than predicting the loss of trained featurizers. In Appendix~\ref{app:exp6} we observe that this mechanism is present, and that featurizers avoid it either by giving up consistency or by merging.

Theorem \ref{thm:implicit_penalty} makes no assumption on how often the blocks of the recovered arrangement are active together. The lower bound for the noise term only uses the supports in which exactly one of them is active and all other supports can only increase the noise term (this follows from the first inequality in \eqref{lowerbound_NT}). More co-activation lowers $\min_k\pi_k$ and thus the constant, but it is not needed for the penalty.

For a featurizer whose recovered arrangement is the true one, $C_k=B_k$, the penalty is of order $\kappa^2$. A featurizer with a better conditioned recovered arrangement, $\kappa_C<\kappa$, can therefore have a smaller loss, at the price of a larger fitting error. The following example illustrates this effect. 

Consider the setting of Experiment 1, where we have $m=2$ blocks, namely a plane $B_1=P$ and a line $B_2=L$. The angle between $P$ and $L$ is $\theta$. For simplicity, we replace the background by isotropic noise $\xi$ in $\mathbb R^3$ with variance $\sigma^2=0.01$, and we assume that exactly one of the two blocks is active, each with probability $1/2$ and with a standard Gaussian coefficient. The value of $\sigma^2$ is larger than the noise in the experiments. It is chosen to represent the effect of the background. We compare the true arrangement with two alternatives: a \emph{tilted} one, whose recovered arrangement is $P$ and a line at a larger angle $\varphi>\theta$, and a \emph{merged} one, $\hat x=Qx$ with $Q$ the orthogonal projection onto $P$. All three losses are explicit. We obtain the following values. 
\begin{center}
\small
\begin{tabular}{cccc|ccccc}
\hline
 & \multicolumn{3}{c|}{true arrangement} & \multicolumn{5}{c}{best alternative}\\
true $\kappa$ & fitting error & noise term & loss & type & $\kappa_C$ & fitting error & noise term & loss\\
\hline
1.5 & 0 & 0.019 & 0.019 & tilted & 1.48 & 0.000 & 0.019 & 0.019\\
2 & 0 & 0.028 & 0.028 & tilted & 1.94 & 0.001 & 0.027 & 0.027\\
3 & 0 & 0.053 & 0.053 & tilted & 2.78 & 0.003 & 0.046 & 0.049\\
5 & 0 & 0.133 & 0.133 & merged & -- & 0.039 & 0.010 & 0.049\\
10 & 0 & 0.508 & 0.508 & merged & -- & 0.010 & 0.010 & 0.020\\
20 & 0 & 2.008 & 2.008 & merged & -- & 0.002 & 0.010 & 0.012\\
\hline
\end{tabular}
\end{center}
The true arrangement is never optimal: its noise term grows like $\kappa^2$, while the best alternative accepts a small fitting error for a much smaller noise term, either because its recovered arrangement is better conditioned (tilted) or because it consists of a single block (merged). Tilting is optimal for $\kappa\leq3$ and merging for $\kappa\geq5$. This agrees qualitatively with Table~\ref{tab:exp1}.

Later in Appendix~\ref{app:exp6}, we explore this connection by comparing alternative arrangements, relaxing encoder constraints, and varying the mechanism for active block selection.

\begin{proof}[Proof of Theorem \ref{thm:implicit_penalty}]
We first prove that $\kappa_C<\infty$. By \eqref{formula_kappa}, $\kappa_C = \infty$ if and only if there exist $y_k\in C_k$, not all zero, with $\sum_{k=1}^b y_k=0$. Since $A$ is consistent, we have $y_k=A_k(y_1+\cdots+y_b)=0$ for all $k$. So we have $\kappa_C<\infty$.

Next, we show that the loss decomposes in the prescribed way. For this, recall $x=p + \sigma\xi$ and $\hat x = A_Sx$. Then, $$x-\hat x=(I-A_S)p+\sigma(I-A_S)\xi.$$
Expanding the squared norm on the right hand side gives the two squared terms and a mixed term. The mixed term is linear in $\xi$. Since $S$ and $\xi$ are independent given $p$, and since $\mathbb E(\xi\mid p)=0$ by \eqref{ass1}, the expectation of the mixed term vanishes. Moreover,
$$\mathbb E_p\,\mathbb E\, (\Vert(I-A_S)\xi\Vert^2\mid p)=\mathbb E_p\,\mathbb E \, \operatorname{tr}\big((I-A_S)^T(I-A_S)\,\mathbb E[\xi\xi^T\mid p]\big)=\mathbb E\,\Vert I-A_S\Vert_F^2.$$
This gives $\mathrm{NT}=\sigma^2\,\mathbb E\,\Vert I-A_S\Vert_F^2$. This shows $\mathcal L(A) = \mathrm{FE} +\mathrm{NT}$ as stated. 

Next, we bound $\mathrm{NT}$ from below.
Recall that $V:=C_1+\cdots+C_b$ and $W_T:=\sum_{j\in T}C_j$, and that the orthogonal projection onto $W_T^\perp$ is $P_{W_T^\perp}$.
Since $\kappa_C<\infty$, the map $C_1\times\cdots\times C_b\to V, (y_1,\ldots,y_b)\mapsto y=y_1+\cdots+y_b$ is a linear isomorphism. Therefore, we have well-defined projections $\Pi_k: V\to C_k, y\mapsto y_k$. Since $A$ is assumed to be a consistent featurizer, $A_k|_V=\Pi_k$.

Now fix $k$ and a support $S$ with $S\cap K=\{k\}$, so that $A_S=A_k+\sum_{j\in T}A_j$. Since $C_j$ is the image of $A_j$, and since $C_j \subseteq W_T$ for $j\in T$, we have $P_{W_T^\perp}A_j=0$. This gives $$P_{W_T^\perp}(I-A_S)=P_{W_T^\perp}(I-A_k).$$ 

Since an orthogonal projection does not increase the Frobenius norm, and since the Frobenius norm of a matrix is at least the operator norm of its restriction to $V$, we get
$$ \underbrace{\Vert I-A_S\Vert_F}_\text{total reconstruction map} \geq\ \underbrace{\Vert P_{W_T^\perp}(I-A_k)\Vert_F}_\text{background block maps eliminated}\ \geq\ \max_{v\in V,\,\Vert v\Vert=1}\Vert P_{W_T^\perp}(I-A_k)v\Vert.$$

For $v\in V$ we have $(I-A_k)v=v-\Pi_kv\in V$. Hence the definition \eqref{def_gamma} of $\gamma$ yields
$$\Vert I-A_S\Vert_F\ \geq\ \gamma\max_{v\in V,\,\Vert v\Vert=1}\Vert v-\Pi_kv\Vert=\gamma\,\Vert I-\Pi_k\Vert.$$
Here $\Pi_k$ is viewed as a map $V\to V$. It satisfies $\Pi_k^2=\Pi_k$ and $\Pi_k\neq 0$ because $C_k\neq\{0\}$. Moreover, $\Pi_k\neq I$, because $b\geq2$ and $\Pi_k$ vanishes on $C_l\neq\{0\}$ for $l\neq k$. For such a projection we have $\Vert I-\Pi_k\Vert=\Vert\Pi_k\Vert$ \cite{Szyld2006}. We get 
\begin{equation}\label{lowerbound_NT}
\begin{aligned}
\mathrm{NT} = \sigma^2\,\mathbb E\,\Vert I-A_S\Vert_F^2 & \geq \sigma^2\sum_{k=1}^b\pi_k\cdot\mathbb E\big(\Vert I-A_S\Vert_F^2\mid S\cap K=\{k\}\big)\\
&\geq\ \gamma^2\sigma^2\sum_{k=1}^b\pi_k\Vert\Pi_k\Vert^2\\
&\geq\ \gamma^2\sigma^2\min_k\pi_k\cdot\sum_{k=1}^b\Vert\Pi_k\Vert^2.
\end{aligned}
\end{equation}

It remains to show that $\kappa_C^2\leq\sum_k\Vert\Pi_k\Vert^2$. Let $U=[U_1\ \cdots\ U_b]$, where $U_k$ has orthonormal columns that span $C_k$. By~\eqref{formula_kappa}, $\kappa_C=1/\sigma_{\min}(U)$. We use the characterization of the smallest singular value 
$$\frac{1}{\sigma_{\min}(U)} = \max_{\Vert Uw\Vert = 1} \Vert w\Vert.$$
Write $w=(w_1,\ldots,w_b)$. Then $Uw = U_1w_1 + \cdots + U_bw_b$. In particular, $\Pi_k (Uw) = U_kw_k$, so that $\Vert \Pi_k (Uw) \Vert = \Vert w_k\Vert$, since $U_k$ has orthonormal columns. This implies
$$\kappa_C^2  =\max_{\Vert Uw\Vert = 1} \sum_{k=1}^b \Vert \Pi_k (Uw) \Vert^2 \leq \max_{\Vert Uw\Vert = 1} \sum_{k=1}^b \Vert \Pi_k\Vert^2 \cdot \Vert Uw \Vert^2 = \sum_{k=1}^b \Vert \Pi_k\Vert^2.$$
\end{proof}

\bigskip

\subsection{Experiment 6 in detail}
\label{app:exp6}
In Experiment~1, the algorithms merge $P$ and $L$ even when the two are never active together, and even when the decoder starts at the true features (Table~\ref{tab:truth-start}). Theorem~\ref{thm:implicit_penalty} gives a possible explanation for this. A consistent featurizer, which returns the correct contributions of the configuration, pays a penalty in the reconstruction loss that grows with the condition number. In this section, we measure this cost in the setting of Experiment~1 and investigate how a featurizer could avoid it. Unlike in the example following Theorem~\ref{thm:implicit_penalty} we keep the background features. First, we fix the decoder at different arrangements and optimize only the encoder (Appendix~\ref{app:alternatives}). Then, we keep the true decoder and vary the encoder and the selection of active blocks (Appendix~\ref{app:consistency}).

\paragraph{Data.}
We use the data model and condition numbers of Experiment~1, without additional denoising noise during training.
The standard deviation of the observation noise after rescaling is approximately $0.0292.$

In addition to the original support distribution, we use the parameter
\begin{equation}\label{def_q}
q=\Pr(P,L\text{ both active}\mid P\text{ or }L\text{ active}).
\end{equation}
Setting $q=0$ ensures that $P$ and $L$ are never active together. A featurizer then never has to separate their contributions within one observation. So we can test whether their condition number affects recovery even though they never co-occur.
We preserve the marginal activation probability $5/66$ of each feature and the total of five active features per observation.
For each distribution and three seeds, we generate 200,000 training and 20,000 validation observations. A separate set of 20,000
observations from the original distribution is used to evaluate contribution recovery in Appendix~\ref{app:consistency}.

\subsubsection{Fixed decoder at different arrangements}
\label{app:alternatives}

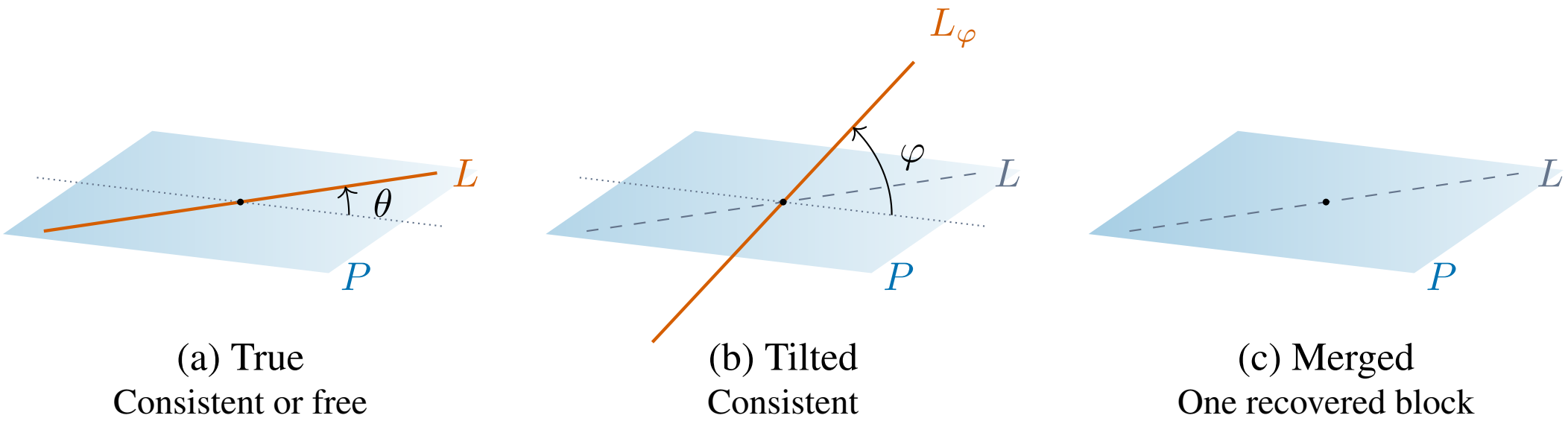
\begin{figure}[!htbp]
\centering
\resizebox{\linewidth}{!}{%
\begin{tikzpicture}[
    x={(-0.55cm,-0.38cm)},
    y={(1cm,-0.12cm)},
    z={(0cm,1cm)},
    scale=1.2
]

\def\angTrue{15}
\def\angTilt{50}

\begin{scope}

    \shade[left color=figblue!30, right color=figblue!6]
        (-1,-1.2,0) -- (1,-1.2,0) --
        (1,1.2,0) -- (-1,1.2,0) -- cycle;

    \draw[figred, thick]
        (0,{-1.5*cos(\angTrue)},{-1.5*sin(\angTrue)})
        --
        (0,{1.5*cos(\angTrue)},{1.5*sin(\angTrue)})
        node[right] {$L$};

    \node[figblue] at (1,1.4,0) {$P$};
    \draw[figgray,densely dotted]
    (0,-1.5,0) -- (0,1.5,0);
    \draw[->,thin]
        plot[domain=0:\angTrue,samples=20]
        (0,{0.8*cos(\x)},{0.8*sin(\x)});

    \node at (0,1.05,0.12) {$\theta$};

    \fill (0,0,0) circle (0.7pt);

    \node[align=center] at (0,0,-1.3)
        {(a) True\\{\small Consistent or free}};

\end{scope}

\begin{scope}[xshift=4cm]

    \shade[left color=figblue!30, right color=figblue!6]
        (-1,-1.2,0) -- (1,-1.2,0) --
        (1,1.2,0) -- (-1,1.2,0) -- cycle;

    \draw[figgray,dashed]
        (0,{-1.5*cos(\angTrue)},{-1.5*sin(\angTrue)})
        --
        (0,{1.5*cos(\angTrue)},{1.5*sin(\angTrue)})
        node[right] {$L$};
    \draw[figgray,densely dotted]
    (0,-1.5,0) -- (0,1.5,0);
    \draw[figred,thick]
        (0,{-1.5*cos(\angTilt)},{-1.5*sin(\angTilt)})
        --
        (0,{1.5*cos(\angTilt)},{1.5*sin(\angTilt)})
        node[above right] {$L_\varphi$};

    \node[figblue] at (1,1.4,0) {$P$};

    \draw[->,thin]
        plot[domain=0:\angTilt,samples=20]
        (0,{0.8*cos(\x)},{0.8*sin(\x)});

    \node at (0,{1.05*cos(\angTilt/2)},
                 {1.05*sin(\angTilt/2)}) {$\varphi$};

    \fill (0,0,0) circle (0.7pt);

    \node[align=center] at (0,0,-1.3)
        {(b) Tilted\\{\small Consistent}};

\end{scope}

\begin{scope}[xshift=8cm]

    \shade[left color=figblue!35, right color=figblue!10]
        (-1,-1.2,0) -- (1,-1.2,0) --
        (1,1.2,0) -- (-1,1.2,0) -- cycle;

    \draw[figgray,dashed]
        (0,{-1.5*cos(\angTrue)},{-1.5*sin(\angTrue)})
        --
        (0,{1.5*cos(\angTrue)},{1.5*sin(\angTrue)})
        node[right] {$L$};

    \node[figblue] at (1,1.4,0) {$P$};

    \fill (0,0,0) circle (0.7pt);

    \node[align=center] at (0,0,-1.3)
        {(c) Merged\\{\small One recovered block}};

\end{scope}

\end{tikzpicture}%
}
\caption{Decoder arrangements.
(a) The true plane and line.
(b) The plane is unchanged and the decoder line is tilted
to a larger angle $\varphi>\theta$.
(c) Both features are represented by the block of $P$.
Dashed lines indicate the original line $L$ when it is
not a separate decoder block. The data are unchanged
in all three settings.}
\label{fig:exp6_arrangements}
\end{figure}

\paragraph{Featurizers.}
We compare four linear featurizers with fixed decoder blocks and prescribed active supports (Figure~\ref{fig:exp6_arrangements}).
The first two use the true arrangement with consistent and unconstrained encoders, respectively. The third uses a tilted arrangement with a consistent encoder, where the line $L$ is replaced by a line $L_\varphi$ at a larger angle $\varphi>\theta$ to $P$. The fourth uses a merged arrangement, where both $P$ and $L$ are represented by a single block $P$.

For each arrangement, the active decoder blocks are prescribed by the generating support $S_0$. In the tilted arrangement, $L_\varphi$ is selected whenever $L$ is active. In the merged arrangement, $P$ is selected whenever at least one of the generating features $P$ and $L$ is active. All four models use the true background blocks with unconstrained encoders.

With the decoder and active supports fixed, we optimize the encoders by least squares, subject to the consistency constraint on the configuration where imposed.

\paragraph{Loss terms.}
For each arrangement, we estimate the fitting error FE and the noise term NT from Theorem~\ref{thm:implicit_penalty} on the validation data. Their sum may differ slightly from the empirical loss due to finite-sample effects.

\paragraph{Results.}
Table~\ref{tab:exp6_alt} shows that both changing the arrangement and relaxing consistency reduce the loss at $\kappa=20$. 

\begin{table}[!htbp]
\centering
\caption{Reconstruction losses at $\kappa=20$ and $q=0$.
Means over three seeds, with standard deviations for the
total loss.}
\label{tab:exp6_alt}
\medskip
\small
\begin{tabular}{l|cccc}
\hline
Arrangement & $\kappa_C$ & FE & NT & Loss \\
\hline
True, consistent & 20.00 & \textbf{10.73} & 0.134
    & $\mathbf{10.866}\pm3.071$ \\
Best tested tilt & 1.82 & 2.42 & 0.058
    & $2.476\pm0.026$ \\
Merged & -- & 1.88 & 0.058
    & $1.939\pm0.007$ \\
True, free & 20.00 & 1.86 & 0.058
    & $\mathbf{1.917}\pm0.005$ \\
\hline
\end{tabular}
\end{table}

All three alternatives achieve a smaller loss than the consistent true arrangement in every run. Tilting reduces the condition number from $20$ to $1.82$ and the loss from $10.87$ to $2.48$. The free encoder achieves a loss of $1.92$ while retaining the original condition number. Compared with the consistent encoder, its fitting error decreases by $8.87$, whereas the noise term decreases by only $0.076$.

\begin{figure}[htbp]
\centering
\includegraphics[width=\linewidth]{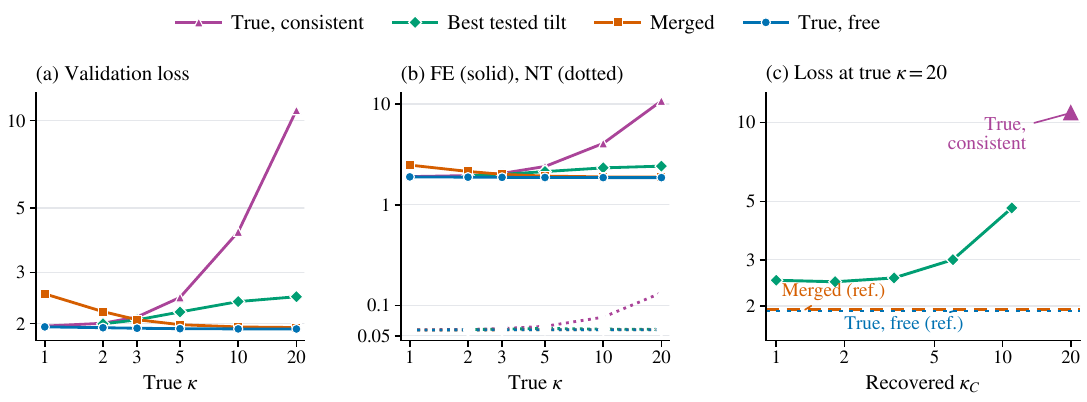}
\caption{Alternative arrangements with $q=0$.
(a) Validation loss.
(b) Fitting error (solid) and noise term (dotted).
(c) Losses at true $\kappa=20$ for the tested tilted
arrangements. The horizontal lines indicate the
reference losses of the merged arrangement and the
free encoder on the true arrangement. Means over three seeds.}
\label{fig:exp6_alt}
\end{figure}

Figure~\ref{fig:exp6_alt} shows that the loss of the consistent true arrangement increases with $\kappa$, while that of the free encoder remains nearly constant and the merged arrangement decreases.

In particular, the free encoder achieves the smallest loss without changing the dictionary. This does not mean that the true contributions are recovered. A consistent featurizer returns the correct contributions of the configuration, and for the true arrangement this is expensive because its loss grows approximately like $\kappa^2$. A featurizer can avoid this cost in two ways. Either it changes the arrangement, by tilting or merging, or it keeps the true dictionary and gives up consistency. In the second case the decoder blocks are correct, but the encoder no longer returns the correct contributions. In this case, the block of $P$ also responds to $L$, and vice versa. In both cases the correct contributions are not recovered. Poor conditioning therefore does not force a particular wrong arrangement, but it makes recovering the correct contributions expensive. Which alternative a featurizer chooses depends on how it selects its active blocks (see Appendix~\ref{app:consistency}).
The full results for all condition numbers are given in Table~\ref{tab:exp6_alt_full}.

\FloatBarrier

\subsubsection{Fixed true decoder}
\label{app:consistency}

We now keep the decoder fixed at the true blocks, so that the arrangement cannot change, and vary the encoder and the selection of active blocks.

\paragraph{Setup.}
The encoders are linear, with no bias. We compare the three models from Table \ref{tab:exp6_models}.

\begin{table}[!htbp]
\centering
\caption{Encoder and active block selection with a fixed decoder.}
\label{tab:exp6_models}
\medskip
\small
\begin{tabular}{c|lll}
\hline
Model & Decoder & Active blocks & Encoder \\
\hline
A & Fixed at the truth & Given & Consistent \\
B & Fixed at the truth & Given & Unconstrained \\
C & Fixed at the truth & TopK & Unconstrained \\
\hline
\end{tabular}
\end{table}

Comparing A and B reveals the cost of consistency when the decoder and active supports are fixed, while comparing B and C helps us understand the role of active block selection.

Models A and B are optimized by least squares. Model C (Vanilla BSF~\cite{Fel2026}) is trained with Adam. At $\kappa=20$ and $q=0$, we also replace TopK with the learned threshold of the Group Lasso BSF~\cite{Fel2026} to test whether merging is specific to TopK selection.

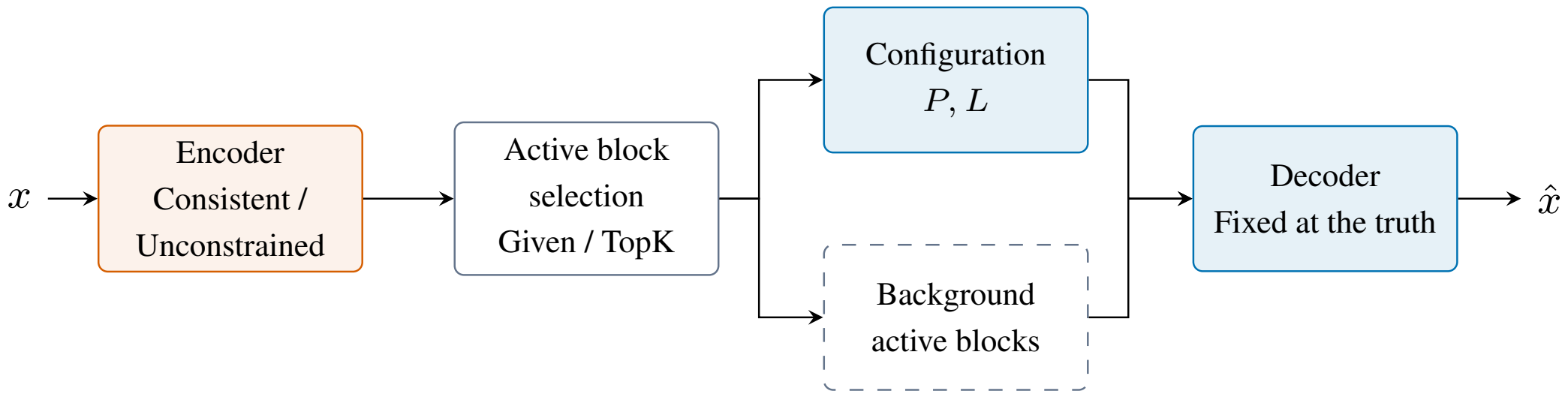
\begin{figure}[!htbp]
\centering
\resizebox{\linewidth}{!}{%
\begin{tikzpicture}[
    every node/.style={font=\small},
    block/.style={
        draw, rounded corners=2pt,
        align=center, minimum height=1.1cm,
        minimum width=2cm
    },
    >=stealth
]

\node (input) at (-1.6,0) {$x$};

\node[block,draw=figred,fill=figred!8] (encoder) at (0,0)
    {\scriptsize Encoder\\{\scriptsize Consistent /}\\{\scriptsize Unconstrained}};

\node[block,draw=figgray] (selection) at (2.7,0)
    {\scriptsize Active block\\{\scriptsize selection}\\{\scriptsize Given / TopK}};

\node[block,draw=figblue,fill=figblue!10] (cfg) at (5.5,0.9)
    {\scriptsize Configuration\\{\scriptsize $P,L$}};

\node[block,draw=figgray,dashed] (bg) at (5.5,-0.9)
    {\scriptsize Background\\{\scriptsize active blocks}};

\node[block,draw=figblue,fill=figblue!10] (decoder) at (8.3,0)
    {\scriptsize Decoder\\{\scriptsize Fixed at the truth}};

\node (output) at (10,0) {$\hat{x}$};

\draw[->] (input) -- (encoder);
\draw[->] (encoder) -- (selection);
\draw[->] (selection.east) -- ++(0.3,0) |- (cfg.west);
\draw[->] (selection.east) -- ++(0.3,0) |- (bg.west);
\draw[->] (cfg.east) -- ++(0.3,0) |- (decoder.west);
\draw[->] (bg.east) -- ++(0.3,0) |- (decoder.west);
\draw[->] (decoder) -- (output);

\end{tikzpicture}%
}
\caption{Fixed-decoder experiment. We vary the encoder constraint and active block selection while keeping the decoder at the true feature arrangement.}
\label{fig:exp6_fixed_decoder}
\end{figure}

\paragraph{Evaluation.}
We measure the deviation from consistency of the maps $A_P$ and $A_L$ (see Appendix~\ref{app:loss}) before active block selection by the two errors
$$
E_{\mathrm{diag}}=
\sum_{i\in\{P,L\}}
\|A_iU_i-U_i\|_F^2,\qquad E_{\mathrm{off}}=
\sum_{\substack{i,j\in\{P,L\}\\i\ne j}}
\|A_jU_i\|_F^2,
$$
where $U_i$ is a matrix whose columns form an orthonormal basis of block $i$.
The diagonal error measures how much each map deviates from the identity on its own block, while the off-diagonal error measures its response to the other block.

We measure the recovery of the contribution of $L$ by the coefficient of determination $R_L^2$ of $\widehat p_L$ against $p_L$. Here, the estimated contribution is $\widehat p_L(x)=A_Lx$ if $L$ is selected and zero otherwise.
We compute it on test points from the original distribution where $L$ is active, separately for points where $P$ is inactive (alone) and active (together). Since $P$ and $L$ are active together in only $0.47\%$ of the test observations, the values for together are less stable.

We estimate FE and NT as in Appendix~\ref{app:alternatives}. With learned active block selection, the selected blocks depend on the noise, so the loss decomposition of Theorem~\ref{thm:implicit_penalty} need not hold, and we report FE and NT only as diagnostics.

Theorem~\ref{thm:implicit_penalty} applies to Model A. We estimate $\gamma$ from \eqref{def_gamma} using up to 2,000 sampled supports containing exactly one configuration block. At $\kappa=20$ and $q=0$, the resulting estimate of
$\gamma^2\sigma^2\min_k\pi_k\kappa^2$ is $0.015$. Since the minimum defining $\gamma$ is estimated from sampled supports, this value is not a certified lower bound. We do not apply the theorem to Model B, which relaxes consistency, or to the TopK and threshold models, whose support selection depends on the noisy input.

\paragraph{Results.}

\begin{figure}[!htbp]
\centering
\includegraphics[width=\linewidth]{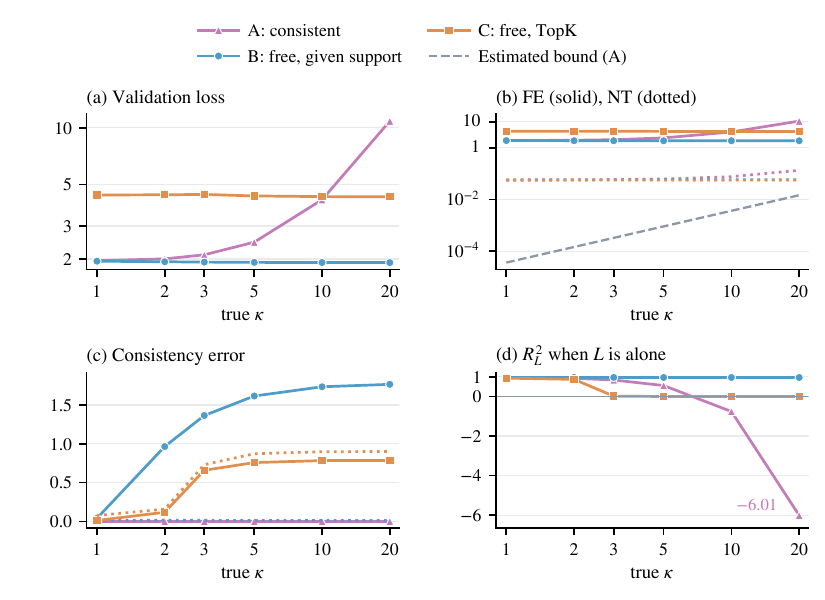}
\caption{Fixed true decoder, with $q=0$ for training and validation.
(a) Validation loss. (b) FE (solid) and NT (dotted).
(c) Off-diagonal $E_{\mathrm{off}}$ (solid) and diagonal
$E_{\mathrm{diag}}$ (dotted) consistency errors.
(d) Contribution $R_L^2$ on original-distribution test points
where $L$ is the only active configuration feature.
The grey dashed line is the estimate of the lower bound
of Theorem~\ref{thm:implicit_penalty} for A from sampled supports,
not a certified bound. FE and NT for C are diagnostics.
Means over three seeds.}
\label{fig:exp6_cons}
\end{figure}

\subparagraph{Models A and B.}
The loss of Model A increases with $\kappa$, whereas that of Model B remains nearly constant (Figure~\ref{fig:exp6_cons}(a) and Tables~\ref{tab:exp6_cons} and~\ref{tab:exp6_cons_paper}). 
With $q=0$, the loss differences
$\mathcal L_A-\mathcal L_B$ at $\kappa=1,2,3,5,10,20$ are $0.01,0.07,0.18,0.54,2.22,8.95$, respectively (Table~\ref{tab:exp6_cons}). For $\kappa\geq5$, the difference is approximately $0.02\kappa^2$.

Since Models A and B use the same decoder and prescribed supports, their loss difference measures the cost of imposing consistency.

To see where this difference comes from, we write $p=p_{\mathrm{cfg}}+p_{\mathrm{bg}}$ for the sum of the configuration and background contributions. The fitting error $\mathrm{FE}=\mathbb E\|(I-A_S)p\|^2$ from Theorem~\ref{thm:implicit_penalty}, with $A_S$ as in Appendix~\ref{app:loss}, decomposes as
$$
\mathrm{FE}=\mathrm{FE}_{\mathrm{cfg}}
+\mathrm{FE}_{\mathrm{bg}}+c_{\mathrm{cfg,bg}},
$$
where
\begin{align*}
\mathrm{FE}_{\mathrm{cfg}}
&=\mathbb E\|(I-A_S)p_{\mathrm{cfg}}\|^2,\quad 
\mathrm{FE}_{\mathrm{bg}}
=\mathbb E\|(I-A_S)p_{\mathrm{bg}}\|^2,\\
c_{\mathrm{cfg,bg}}
&=2\mathbb E\langle (I-A_S)p_{\mathrm{cfg}},
(I-A_S)p_{\mathrm{bg}}\rangle.
\end{align*}
With prescribed supports and independent centered coefficients conditional on the generating support, the mixed term vanishes in expectation.

At $\kappa=20$ and $q=0$ (see~\eqref{def_q}),
relaxing consistency reduces the background error by $8.87$, accounting for approximately $99\%$ of the loss reduction (Table~\ref{tab:exp6_background}). The configuration error changes little, and the noise term decreases by only $0.076$.

Thus, in our experiment, maintaining consistency is costly mainly because of the background contributions (Figure~\ref{fig:exp6_cons}(b)). When $P$ and $L$ nearly intersect, consistency requires the maps $A_P$ and $A_L$ to distinguish between contributions from two similar subspaces. Consequently, these maps may also be highly sensitive to components of the background contributions. The extent of this amplification also depends on the background geometry and is not quantified by Theorem~\ref{thm:implicit_penalty}. Further mathematical investigations are needed here.
\bigskip

\begin{table}[!htbp]
\centering
\caption{Background reconstruction error at $\kappa=20$, with the true decoder and given
supports (means over three seeds). The remainder is
$\widehat{\mathcal L}-\widehat{\mathrm{FE}}_{\mathrm{cfg}}
-\widehat{\mathrm{FE}}_{\mathrm{bg}}-\widehat{\mathrm{NT}}$;
it includes finite-sample mixed terms and noise-estimation error.}
\label{tab:exp6_background}
\medskip
\small
\begin{tabular}{ll|ccccc}
\hline
Data & Encoder & $\widehat{\mathrm{FE}}_{\mathrm{cfg}}$ & $\widehat{\mathrm{FE}}_{\mathrm{bg}}$ & $\widehat{\mathrm{NT}}$ & Remainder & Loss \\
\hline
$q=0$ & Consistent & 0.0360 & \textbf{10.6903} & 0.1337 & 0.0059 & 10.8660 \\
$q=0$ & Free & 0.0395 & \textbf{1.8207} & 0.0576 & -0.0007 & 1.9170 \\
\hline
Original & Consistent & 0.0345 & 10.3333 & 0.1275 & 0.0334 & 10.5288 \\
Original & Free & 0.0946 & 1.7925 & 0.0575 & -0.0011 & 1.9435 \\
\hline
\end{tabular}
\end{table}

\bigskip

\subparagraph{Model B.}
Figure~\ref{fig:exp6_cons}(c) shows that with the true active blocks given, Model B has small diagonal consistency errors, while its off-diagonal error increases from $0.04$ at $\kappa=1$ to $1.77$ at $\kappa=20$ for $q=0$. Since $P$ and $L$ never co-occur during training with $q=0$, the encoder is not required to separate their contributions in the
same observation.

At $\kappa=20$, the contribution $R^2$ of $L$ on the original-distribution test data is $0.96$ when $L$ is active without $P$ (Figure~\ref{fig:exp6_cons}(d)), but drops to $-0.17$ when both are active (Table~\ref{tab:exp6_cons}). No merging occurs in any of the 36 runs of Model B.
Thus, a poorly conditioned dictionary can achieve a small reconstruction loss without merging, but the individual contributions may still be recovered incorrectly.

\begin{figure}[!htbp]
\centering
\includegraphics[width=\linewidth]{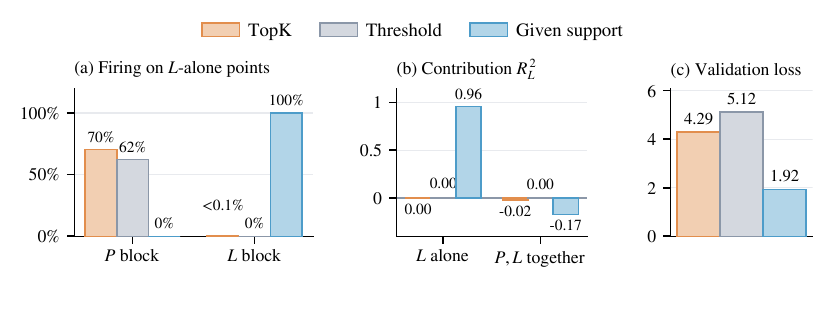}
\caption{Active block selection with the true decoder at $\kappa=20$ and $q=0$.
(a) Firing frequencies when $L$ but not $P$ is active.
(b) Contribution $R_L^2$ of the line on the two test subsets.
(c) Validation loss. Means over three seeds.}
\label{fig:exp6_gate}
\end{figure}

\subparagraph{Model C.}
Model C merges $P$ and $L$ in all 24 runs with $\kappa\geq3$ across the two support distributions. At $\kappa=20$ and $q=0$, the block of $P$ fires on about $70\%$ of test observations where $L$ is active without $P$, whereas the block of $L$ fires on fewer
than $0.1\%$ (Figure~\ref{fig:exp6_gate}(a)). The contribution $R^2$ of Model C is approximately zero even when $L$ is active without $P$ (Figure~\ref{fig:exp6_gate}(b)). Its validation loss is $4.29$, compared with $1.92$ for Model B (Figure~\ref{fig:exp6_gate}(c)), which does not merge.

Merging also occurs in all three runs with the threshold gate at $\kappa=20$ (Table~\ref{tab:exp6_gate}), with an average of $5.02$ active blocks per observation. The observed merging is therefore not specific to TopK.

Redrawing the additive noise changes the selected support on $24\%$ of validation observations with TopK and $25\%$ with threshold selection. Although the empirical mixed terms are small, the noise-independence assumption of Theorem~\ref{thm:implicit_penalty} is not satisfied. 
Moreover, at $\kappa=20$, we observe no validation points where the block of $L$ is the only selected configuration block. The empirical estimate of $\min_k\pi_k$ is therefore zero.
Thus, merging removes the lower bound of Theorem~\ref{thm:implicit_penalty}, but it does not lead to a smaller loss than Model B.

\begin{table}[!htbp]
\centering
\caption{Active block selection with the true decoder at $\kappa=20$ and $q=0$. Means over three seeds. Firing frequencies and $R_L^2$ use the original-distribution test data; other quantities use validation data. Alone means that the other configuration feature is inactive.}
\label{tab:exp6_gate}
\medskip
\small
\begin{tabular}{l|ccc}
\hline
 & TopK & Threshold & Given support \\
\hline
Validation loss & 4.29 & 5.12 & 1.92 \\
Mean active blocks & 5.00 & 5.02 & 5.00 \\
\hline
$P$ block fires on $L$-alone points & 70\% & 62\% & 0\% \\
$L$ block fires on $L$-alone points & $<0.1\%$ & 0\% & 100\% \\
$L$ block fires on $P$-alone points & 0\% & 0\% & 0\% \\
$R_L^2$ alone & 0.00 & 0.00 & 0.96 \\
$R_L^2$ together & -0.02 & 0.00 & -0.17 \\
Runs with merging & 3/3 & 3/3 & 0/3 \\
\hline
Support changes after redrawing noise & 24\% & 25\% & 0\% \\
Mixed term of signal and noise & 0.006 & 0.003 & 0.000 \\
Loss minus estimated FE and NT & 0.006 & 0.002 & 0.000 \\
Singleton probabilities $\pi_P,\pi_L$ & 0.164, 0.000 & 0.160, 0.000 & 0.075, 0.078 \\
\hline
\end{tabular}
\end{table}

Figures~\ref{fig:exp6_gate} and~\ref{fig:exp6_cons} show two different ways in which the recovery of individual contributions can fail even when the true decoder is given. Model B approximately preserves the contributions from each block in isolation, but fails to separate them. Model C increasingly fails at both (Figure~\ref{fig:exp6_cons}(c)).
Merging occurs already at $\kappa=3$, where Model A still achieves a smaller reconstruction loss than Model C (Figure~\ref{fig:exp6_cons}(a)).
The observed merging is thus not evidence that a merged representation necessarily achieves a smaller loss than a consistent representation with prescribed supports.

\paragraph{Summary.}
Theorem~\ref{thm:implicit_penalty} establishes a connection between conditioning and the reconstruction loss under its stated assumptions. 
Our experiments show that the cost of consistency can be reduced either by changing the arrangement or by relaxing consistency while keeping the true dictionary. Learned active block selection can also lead to merging with the true decoder. 
Here, most of the cost comes from the reconstruction error of the background contributions (FE), rather than from the noise term (NT). How this cost depends on the background geometry remains an open question.

\bigskip 

\FloatBarrier
\makeatletter
\setlength{\@fptop}{0pt}
\setlength{\@fpsep}{2\baselineskip}
\setlength{\@fpbot}{0pt plus 1fil}
\makeatother
\renewcommand{\floatpagefraction}{0.6}
\subsection{Detailed experimental results}
\label{app:experimental-results}

The code for our experiments is available at 
\begin{quote}
    \url{https://github.com/sChoiKr/FeatureDiscoveryConditioning}
\end{quote}

\begin{table}[!htbp]
\centering
\caption{Vanilla BSF started at the ground truth (plane and line), $\kappa=20$, three seeds. The training data either follow the paper's distribution or never contain $P$ and $L$ together. Validation error is measured on the paper's data distribution in both cases. In grey: validation reconstruction error.}
\label{tab:truth-start}
\medskip
\small
\begin{tabular}{ll|cc}
\hline
 & Training data & Paper's data & Never together \\
\hline
Ground-truth init.
 & falsely merged & 0/3 & 0/3 \\
 & \textcolor{figgray}{validation error}
 & \textcolor{figgray}{24.55} & \textcolor{figgray}{25.12} \\
\hline
Ground-truth init., trained
 & falsely merged & 3/3 & 3/3 \\
 & \textcolor{figgray}{validation error}
 & \textcolor{figgray}{4.12} & \textcolor{figgray}{4.20} \\
\hline
Clean init.
 & falsely merged & 0/3 & 0/3 \\
 & \textcolor{figgray}{validation error}
 & \textcolor{figgray}{7.09} & \textcolor{figgray}{7.50} \\
\hline
Clean init., trained
 & falsely merged & 3/3 & 3/3 \\
 & \textcolor{figgray}{validation error}
 & \textcolor{figgray}{4.14} & \textcolor{figgray}{4.20} \\
\hline
Clean init., no denoising noise
 & falsely merged & 3/3 & 3/3 \\
 & \textcolor{figgray}{validation error}
 & \textcolor{figgray}{4.12} & \textcolor{figgray}{4.19} \\
\hline
Clean init., frozen decoder
 & falsely merged & 3/3 & 3/3 \\
 & \textcolor{figgray}{validation error}
 & \textcolor{figgray}{4.26} & \textcolor{figgray}{4.31} \\
\hline
Random init., trained
 & falsely merged & --- & --- \\
 & \textcolor{figgray}{validation error}
 & \textcolor{figgray}{4.49} & \textcolor{figgray}{4.68} \\
\hline
\end{tabular}
\end{table}

\begin{table}[!htbp]
\centering
\caption{Experiment 1 (plane and line), $n=64$: number of runs out of 6 that are correct, falsely merged $P$ and $L$, and falsely split $P$. In parentheses: median reported condition number of the runs with this error, to be compared with the true $\kappa$ on top. In grey: the smallest $R^2$ among the features (mean over the runs).}
\label{tab:exp1}
\medskip
\small
\begin{tabular}{ll|cccccc}
\hline
 & true $\kappa$ & 1 & 2 & 3 & 5 & 10 & 20 \\
\hline
Vanilla BSF & correct & 6 & 3 & 0 & 0 & 0 & 0 \\
 & falsely merged & 0 & 1 (1.1) & 5 (1.0) & 1 (1.0) & 5 (1.0) & 5 (1.0) \\
 & falsely split & 0 & 3 (1.1) & 2 (3.8) & 5 (3.5) & 1 (2.2) & 1 (2.6) \\
 & \textcolor{figgray}{smallest $R^2$} & \textcolor{figgray}{0.90} & \textcolor{figgray}{0.79} & \textcolor{figgray}{0.76} & \textcolor{figgray}{0.59} & \textcolor{figgray}{0.83} & \textcolor{figgray}{0.83} \\
\hline
SASA & correct & 5 & 4 & 0 & 0 & 0 & 0 \\
 & falsely merged & 0 & 0 & 3 (1.0) & 1 (6.9) & 5 (2.9) & 4 (3.2) \\
 & falsely split & 1 (1.2) & 2 (4.4) & 3 (5.9) & 5 (1.9) & 1 (2.0) & 3 (1.1) \\
 & \textcolor{figgray}{smallest $R^2$} & \textcolor{figgray}{0.73} & \textcolor{figgray}{0.78} & \textcolor{figgray}{0.70} & \textcolor{figgray}{0.52} & \textcolor{figgray}{0.66} & \textcolor{figgray}{0.61} \\
\hline
TopK SAE & correct & 6 & 0 & 0 & 0 & 0 & 0 \\
 & falsely merged & 0 & 0 & 1 (1.0) & 1 (1.0) & 2 (1.0) & 2 (1.0) \\
 & falsely split & 0 & 6 (1.2) & 5 (1.0) & 5 (1.0) & 4 (1.0) & 4 (1.0) \\
 & \textcolor{figgray}{smallest $R^2$} & \textcolor{figgray}{0.47} & \textcolor{figgray}{0.44} & \textcolor{figgray}{0.46} & \textcolor{figgray}{0.47} & \textcolor{figgray}{0.47} & \textcolor{figgray}{0.47} \\
\hline
SAE with clustering & correct & 0 & 0 & 0 & 0 & 0 & 0 \\
 & falsely merged & 0 & 1 (1.0) & 1 (1.0) & 2 (1.1) & 2 (1.0) & 2 (1.0) \\
 & falsely split & 6 (1.1) & 6 (1.2) & 6 (1.0) & 6 (1.0) & 6 (1.0) & 6 (1.0) \\
 & \textcolor{figgray}{smallest $R^2$} & \textcolor{figgray}{0.47} & \textcolor{figgray}{0.44} & \textcolor{figgray}{0.46} & \textcolor{figgray}{0.46} & \textcolor{figgray}{0.47} & \textcolor{figgray}{0.47} \\
\hline
Grassmannian BSF & correct & 3 & 0 & 0 & 0 & 0 & 0 \\
 & falsely merged & 0 & 4 (1.2) & 3 (1.0) & 0 & 1 (1.1) & 1 (1.1) \\
 & falsely split & 3 (1.1) & 6 (1.2) & 3 (1.1) & 6 (1.1) & 6 (1.0) & 6 (1.0) \\
 & \textcolor{figgray}{smallest $R^2$} & \textcolor{figgray}{0.62} & \textcolor{figgray}{0.59} & \textcolor{figgray}{0.62} & \textcolor{figgray}{0.40} & \textcolor{figgray}{0.40} & \textcolor{figgray}{0.40} \\
\hline
Group Lasso BSF & correct & 1 & 0 & 0 & 0 & 0 & 0 \\
 & falsely merged & 0 & 2 (1.1) & 2 (1.0) & 4 (1.0) & 3 (1.1) & 3 (1.1) \\
 & falsely split & 3 (1.2) & 4 (1.1) & 4 (1.1) & 4 (1.1) & 4 (1.1) & 6 (1.1) \\
 & \textcolor{figgray}{smallest $R^2$} & \textcolor{figgray}{0.41} & \textcolor{figgray}{0.49} & \textcolor{figgray}{0.48} & \textcolor{figgray}{0.49} & \textcolor{figgray}{0.43} & \textcolor{figgray}{0.42} \\
\hline
\end{tabular}
\end{table}

\begin{table}[!htbp]
\centering
\caption{Experiment 2 (three lines), $n=64$: number of runs out of 6 that are correct, falsely merged and falsely split. In parentheses: median reported condition number of the runs with this error, to be compared with the true $\kappa$ on top. In grey: the smallest $R^2$ among the features (mean over the runs).}
\label{tab:exp2}
\medskip
\small
\begin{tabular}{ll|cccccc}
\hline
 & true $\kappa$ & 1 & 2 & 3 & 5 & 10 & 20 \\
\hline
Vanilla BSF & correct & 6 & 4 & 1 & 0 & 0 & 0 \\
 & falsely merged & 0 & 2 (1.6) & 5 (1.8) & 6 (1.7) & 6 (1.0) & 6 (1.0) \\
 & falsely split & 0 & 0 & 0 & 3 (1.7) & 3 (2.8) & 3 (2.4) \\
 & \textcolor{figgray}{smallest $R^2$} & \textcolor{figgray}{0.89} & \textcolor{figgray}{0.84} & \textcolor{figgray}{0.79} & \textcolor{figgray}{0.69} & \textcolor{figgray}{0.70} & \textcolor{figgray}{0.69} \\
\hline
SASA & correct & 6 & 4 & 0 & 0 & 0 & 0 \\
 & falsely merged & 0 & 2 (1.6) & 6 (1.9) & 6 (1.5) & 6 (1.1) & 6 (1.1) \\
 & falsely split & 0 & 0 & 0 & 4 (1.6) & 4 (1.4) & 5 (1.1) \\
 & \textcolor{figgray}{smallest $R^2$} & \textcolor{figgray}{0.90} & \textcolor{figgray}{0.84} & \textcolor{figgray}{0.81} & \textcolor{figgray}{0.66} & \textcolor{figgray}{0.58} & \textcolor{figgray}{0.51} \\
\hline
TopK SAE & correct & 6 & 2 & 0 & 0 & 0 & 0 \\
 & falsely merged & 0 & 0 & 6 (1.0) & 6 (1.0) & 6 (1.0) & 6 (1.0) \\
 & falsely split & 0 & 4 (1.6) & 6 (1.0) & 6 (1.0) & 6 (1.0) & 6 (1.0) \\
 & \textcolor{figgray}{smallest $R^2$} & \textcolor{figgray}{0.91} & \textcolor{figgray}{0.79} & \textcolor{figgray}{0.44} & \textcolor{figgray}{0.45} & \textcolor{figgray}{0.45} & \textcolor{figgray}{0.45} \\
\hline
SAE with clustering & correct & 6 & 0 & 0 & 0 & 0 & 0 \\
 & falsely merged & 0 & 3 (1.5) & 6 (1.0) & 6 (1.1) & 6 (1.0) & 6 (1.1) \\
 & falsely split & 0 & 3 (1.6) & 6 (1.0) & 6 (1.1) & 6 (1.0) & 6 (1.1) \\
 & \textcolor{figgray}{smallest $R^2$} & \textcolor{figgray}{0.90} & \textcolor{figgray}{0.79} & \textcolor{figgray}{0.47} & \textcolor{figgray}{0.42} & \textcolor{figgray}{0.44} & \textcolor{figgray}{0.45} \\
\hline
Grassmannian BSF & correct & 6 & 4 & 0 & 0 & 0 & 0 \\
 & falsely merged & 0 & 2 (1.2) & 6 (1.0) & 6 (1.1) & 6 (1.1) & 6 (1.1) \\
 & falsely split & 0 & 1 (1.2) & 1 (1.2) & 4 (1.2) & 6 (1.1) & 6 (1.1) \\
 & \textcolor{figgray}{smallest $R^2$} & \textcolor{figgray}{0.78} & \textcolor{figgray}{0.69} & \textcolor{figgray}{0.68} & \textcolor{figgray}{0.53} & \textcolor{figgray}{0.38} & \textcolor{figgray}{0.36} \\
\hline
Group Lasso BSF & correct & 1 & 0 & 0 & 0 & 0 & 0 \\
 & falsely merged & 0 & 6 (1.1) & 6 (1.1) & 6 (1.1) & 6 (1.1) & 6 (1.1) \\
 & falsely split & 0 & 5 (1.1) & 5 (1.1) & 5 (1.1) & 5 (1.1) & 4 (1.1) \\
 & \textcolor{figgray}{smallest $R^2$} & \textcolor{figgray}{0.53} & \textcolor{figgray}{0.32} & \textcolor{figgray}{0.39} & \textcolor{figgray}{0.39} & \textcolor{figgray}{0.40} & \textcolor{figgray}{0.47} \\
\hline
\end{tabular}
\end{table}

\begin{table}[!htbp]
\centering
\caption{Experiment 3 (two planes), $n=64$: number of runs out of 6 that are correct, falsely merged and falsely split. In parentheses: median reported condition number of the runs with this error, to be compared with the true $\kappa$ on top. In grey: the smallest $R^2$ among the features (mean over the runs).}
\label{tab:exp3}
\medskip
\small
\begin{tabular}{ll|cccccc}
\hline
 & true $\kappa$ & 1 & 2 & 3 & 5 & 10 & 20 \\
\hline
Vanilla BSF & correct & 6 & 4 & 0 & 0 & 0 & 0 \\
 & falsely merged & 0 & 0 & 0 & 0 & 0 & 0 \\
 & falsely split & 0 & 2 (5.1) & 6 (1.3) & 6 (1.6) & 6 (2.2) & 6 (2.5) \\
 & \textcolor{figgray}{smallest $R^2$} & \textcolor{figgray}{0.89} & \textcolor{figgray}{0.75} & \textcolor{figgray}{0.70} & \textcolor{figgray}{0.65} & \textcolor{figgray}{0.63} & \textcolor{figgray}{0.56} \\
\hline
SASA & correct & 4 & 5 & 1 & 0 & 0 & 0 \\
 & falsely merged & 0 & 0 & 0 & 0 & 1 (5.7) & 1 (5.6) \\
 & falsely split & 2 (1.2) & 1 (1.6) & 5 (1.4) & 6 (2.5) & 6 (6.2) & 6 (5.9) \\
 & \textcolor{figgray}{smallest $R^2$} & \textcolor{figgray}{0.71} & \textcolor{figgray}{0.84} & \textcolor{figgray}{0.77} & \textcolor{figgray}{0.59} & \textcolor{figgray}{0.50} & \textcolor{figgray}{0.49} \\
\hline
TopK SAE & correct & 6 & 0 & 0 & 0 & 0 & 0 \\
 & falsely merged & 0 & 0 & 0 & 1 (1.0) & 1 (1.0) & 1 (1.0) \\
 & falsely split & 0 & 6 (1.4) & 6 (1.2) & 5 (1.0) & 5 (1.0) & 5 (1.0) \\
 & \textcolor{figgray}{smallest $R^2$} & \textcolor{figgray}{0.45} & \textcolor{figgray}{0.40} & \textcolor{figgray}{0.42} & \textcolor{figgray}{0.45} & \textcolor{figgray}{0.46} & \textcolor{figgray}{0.46} \\
\hline
SAE with clustering & correct & 0 & 0 & 0 & 0 & 0 & 0 \\
 & falsely merged & 0 & 1 (13.5) & 1 (1.8) & 2 (1.1) & 2 (1.2) & 2 (1.0) \\
 & falsely split & 6 (1.2) & 6 (1.4) & 6 (1.2) & 5 (1.1) & 6 (1.1) & 6 (1.1) \\
 & \textcolor{figgray}{smallest $R^2$} & \textcolor{figgray}{0.49} & \textcolor{figgray}{0.39} & \textcolor{figgray}{0.41} & \textcolor{figgray}{0.52} & \textcolor{figgray}{0.45} & \textcolor{figgray}{0.45} \\
\hline
Grassmannian BSF & correct & 1 & 1 & 0 & 0 & 0 & 0 \\
 & falsely merged & 0 & 0 & 1 (1.2) & 1 (1.1) & 0 & 1 (1.1) \\
 & falsely split & 5 (1.1) & 5 (1.5) & 6 (1.2) & 6 (1.1) & 6 (1.1) & 6 (1.1) \\
 & \textcolor{figgray}{smallest $R^2$} & \textcolor{figgray}{0.47} & \textcolor{figgray}{0.56} & \textcolor{figgray}{0.47} & \textcolor{figgray}{0.41} & \textcolor{figgray}{0.39} & \textcolor{figgray}{0.39} \\
\hline
Group Lasso BSF & correct & 0 & 0 & 0 & 0 & 0 & 0 \\
 & falsely merged & 0 & 0 & 1 (1.2) & 4 (1.2) & 3 (1.2) & 4 (1.2) \\
 & falsely split & 3 (1.2) & 6 (1.2) & 5 (1.2) & 5 (1.1) & 5 (1.2) & 5 (1.2) \\
 & \textcolor{figgray}{smallest $R^2$} & \textcolor{figgray}{0.36} & \textcolor{figgray}{0.38} & \textcolor{figgray}{0.38} & \textcolor{figgray}{0.46} & \textcolor{figgray}{0.40} & \textcolor{figgray}{0.40} \\
\hline
\end{tabular}
\end{table}

\begin{table}[!htbp]
\centering
\caption{Experiment 4: number of groups out of 12 (4 groups, 3 runs) with each error, and in parentheses the median reported condition number of these groups. Third row: groups with a shared candidate that holds the common line and none of the members' own directions. In the easy version the same features are taken as ``groups'' but share nothing. The role of the easy setting is to be the control. In grey: mean $R^2$ of these features.}
\label{tab:exp4}
\medskip
\small
\begin{tabular}{ll|cc}
\hline
 & & easy (control) & hard \\
 & true $\kappa$ of a group & 1.4 & 100 \\
\hline
Vanilla BSF & falsely merged & 0 & 12 (1.2) \\
 & falsely split & 4 (2.7) & 9 (1.2) \\
 & block for the common line & -- & 2 \\
 & \textcolor{figgray}{$R^2$} & \textcolor{figgray}{0.67} & \textcolor{figgray}{0.50} \\
\hline
SASA & falsely merged & 0 & 12 (1.3) \\
 & falsely split & 4 (4.4) & 9 (1.3) \\
 & block for the common line & -- & 5 \\
 & \textcolor{figgray}{$R^2$} & \textcolor{figgray}{0.70} & \textcolor{figgray}{0.50} \\
\hline
TopK SAE & falsely merged & 0 & 7 (1.1) \\
 & falsely split & 0 & 5 (1.1) \\
 & block for the common line & -- & 12 \\
 & \textcolor{figgray}{$R^2$} & \textcolor{figgray}{0.50} & \textcolor{figgray}{0.48} \\
\hline
SAE with clustering & falsely merged & 0 & 8 (1.2) \\
 & falsely split & 12 (1.3) & 12 (1.1) \\
 & block for the common line & -- & 12 \\
 & \textcolor{figgray}{$R^2$} & \textcolor{figgray}{0.50} & \textcolor{figgray}{0.48} \\
\hline
Grassmannian BSF & falsely merged & 0 & 10 (1.2) \\
 & falsely split & 8 (1.4) & 7 (1.2) \\
 & block for the common line & -- & 4 \\
 & \textcolor{figgray}{$R^2$} & \textcolor{figgray}{0.43} & \textcolor{figgray}{0.42} \\
\hline
Group Lasso BSF & falsely merged & 0 & 6 (1.3) \\
 & falsely split & 6 (1.5) & 9 (1.2) \\
 & block for the common line & -- & 12 \\
 & \textcolor{figgray}{$R^2$} & \textcolor{figgray}{0.61} & \textcolor{figgray}{0.45} \\
\hline
\end{tabular}
\end{table}

\begin{table}[!htbp]
\centering
\caption{Experiment 5, TopK SAE with 128 to 1024 directions, $n=64$: number of runs out of 3, and in parentheses the median reported condition number of the runs with this error. In grey: smallest $R^2$ among the features.}
\label{tab:exp5}
\medskip
\footnotesize
\begin{tabular}{ll|cccccc}
\hline
directions & true $\kappa$ & 1 & 2 & 3 & 5 & 10 & 20 \\
\hline
\multicolumn{8}{l}{\emph{three lines}} \\
128 & correct & 3 & 2 & 0 & 0 & 0 & 0 \\
 & falsely merged & 0 & 1 (1.0) & 1 (1.0) & 3 (1.0) & 3 (1.1) & 3 (1.1) \\
 & falsely split & 0 & 1 (1.0) & 3 (1.7) & 3 (1.0) & 3 (1.1) & 3 (1.1) \\
 & \textcolor{figgray}{$R^2$} & \textcolor{figgray}{0.89} & \textcolor{figgray}{0.69} & \textcolor{figgray}{0.57} & \textcolor{figgray}{0.59} & \textcolor{figgray}{0.60} & \textcolor{figgray}{0.60} \\
\hline
256 & correct & 3 & 2 & 0 & 0 & 0 & 0 \\
 & falsely merged & 0 & 0 & 3 (1.0) & 3 (1.1) & 3 (1.1) & 3 (1.0) \\
 & falsely split & 0 & 1 (1.6) & 3 (1.0) & 3 (1.1) & 3 (1.1) & 3 (1.0) \\
 & \textcolor{figgray}{$R^2$} & \textcolor{figgray}{0.89} & \textcolor{figgray}{0.79} & \textcolor{figgray}{0.40} & \textcolor{figgray}{0.44} & \textcolor{figgray}{0.45} & \textcolor{figgray}{0.45} \\
\hline
512 & correct & 3 & 2 & 0 & 0 & 0 & 0 \\
 & falsely merged & 0 & 0 & 3 (1.1) & 3 (1.0) & 3 (1.1) & 3 (1.1) \\
 & falsely split & 0 & 1 (1.6) & 3 (1.1) & 3 (1.0) & 3 (1.1) & 3 (1.1) \\
 & \textcolor{figgray}{$R^2$} & \textcolor{figgray}{0.89} & \textcolor{figgray}{0.79} & \textcolor{figgray}{0.47} & \textcolor{figgray}{0.44} & \textcolor{figgray}{0.45} & \textcolor{figgray}{0.46} \\
\hline
1024 & correct & 3 & 2 & 0 & 0 & 0 & 0 \\
 & falsely merged & 0 & 0 & 2 (1.0) & 3 (1.0) & 3 (1.0) & 3 (1.0) \\
 & falsely split & 0 & 1 (1.6) & 3 (1.0) & 3 (1.0) & 3 (1.0) & 3 (1.0) \\
 & \textcolor{figgray}{$R^2$} & \textcolor{figgray}{0.89} & \textcolor{figgray}{0.79} & \textcolor{figgray}{0.50} & \textcolor{figgray}{0.44} & \textcolor{figgray}{0.45} & \textcolor{figgray}{0.45} \\
\hline
\multicolumn{8}{l}{\emph{two planes}} \\
128 & correct & 3 & 0 & 0 & 0 & 0 & 0 \\
 & falsely merged & 0 & 0 & 0 & 0 & 0 & 0 \\
 & falsely split & 0 & 3 (1.4) & 3 (1.0) & 3 (1.0) & 3 (1.0) & 3 (1.0) \\
 & \textcolor{figgray}{$R^2$} & \textcolor{figgray}{0.45} & \textcolor{figgray}{0.41} & \textcolor{figgray}{0.42} & \textcolor{figgray}{0.44} & \textcolor{figgray}{0.45} & \textcolor{figgray}{0.45} \\
\hline
256 & correct & 3 & 0 & 0 & 0 & 0 & 0 \\
 & falsely merged & 0 & 0 & 0 & 0 & 0 & 0 \\
 & falsely split & 0 & 3 (1.5) & 3 (1.7) & 3 (1.0) & 3 (1.0) & 3 (1.0) \\
 & \textcolor{figgray}{$R^2$} & \textcolor{figgray}{0.43} & \textcolor{figgray}{0.39} & \textcolor{figgray}{0.40} & \textcolor{figgray}{0.44} & \textcolor{figgray}{0.45} & \textcolor{figgray}{0.45} \\
\hline
512 & correct & 3 & 0 & 0 & 0 & 0 & 0 \\
 & falsely merged & 0 & 0 & 1 (10.9) & 0 & 0 & 0 \\
 & falsely split & 0 & 3 (13.1) & 2 (1.4) & 3 (1.0) & 3 (1.0) & 3 (1.0) \\
 & \textcolor{figgray}{$R^2$} & \textcolor{figgray}{0.43} & \textcolor{figgray}{0.39} & \textcolor{figgray}{0.40} & \textcolor{figgray}{0.44} & \textcolor{figgray}{0.45} & \textcolor{figgray}{0.45} \\
\hline
1024 & correct & 3 & 0 & 0 & 0 & 0 & 0 \\
 & falsely merged & 0 & 0 & 0 & 0 & 0 & 0 \\
 & falsely split & 0 & 3 (1.5) & 3 (1.1) & 3 (1.0) & 3 (1.0) & 3 (1.0) \\
 & \textcolor{figgray}{$R^2$} & \textcolor{figgray}{0.43} & \textcolor{figgray}{0.39} & \textcolor{figgray}{0.43} & \textcolor{figgray}{0.44} & \textcolor{figgray}{0.45} & \textcolor{figgray}{0.45} \\
\hline
\end{tabular}
\end{table}

\begin{table}[!htbp]
\centering
\caption{Reconstruction losses for fixed arrangements with prescribed
active supports. All values are means over three seeds, except
$\kappa_C$, which is the median condition number of the best tested
tilted arrangements. FE and NT need not sum to the validation loss
exactly on a finite sample. Training and validation use $q=0$. With the original distribution, all values differ by at most $5\%$.}
\label{tab:exp6_alt_full}
\medskip
\footnotesize
\begin{tabular}{ll|cccccc}
\hline
 & true $\kappa$ & 1 & 2 & 3 & 5 & 10 & 20 \\
\hline
\multicolumn{8}{l}{\emph{Training and validation with $q=0$}} \\
\hline
True, consistent
 & Loss & 1.96 & 2.01 & 2.11 & 2.46 & 4.14 & 10.87 \\
 & FE   & 1.90 & 1.95 & 2.05 & 2.40 & 4.06 & 10.73 \\
 & NT   & 0.057 & 0.058 & 0.059 & 0.062 & 0.077 & 0.134 \\
\hline
Best tested tilt
 & $\kappa_C$ & -- & 1.74 & 2.25 & 2.96 & 2.20 & 1.82 \\
 & Loss & -- & 2.00 & 2.06 & 2.19 & 2.38 & 2.48 \\
 & FE   & -- & 1.94 & 2.00 & 2.13 & 2.32 & 2.42 \\
 & NT   & -- & 0.058 & 0.058 & 0.059 & 0.058 & 0.058 \\
\hline
Merged
 & Loss & 2.53 & 2.20 & 2.06 & 1.98 & 1.95 & 1.94 \\
 & FE   & 2.48 & 2.14 & 2.01 & 1.93 & 1.89 & 1.88 \\
 & NT   & 0.057 & 0.057 & 0.057 & 0.057 & 0.058 & 0.058 \\
\hline
True, free
 & Loss & 1.95 & 1.94 & 1.93 & 1.92 & 1.92 & 1.92 \\
 & FE   & 1.89 & 1.88 & 1.87 & 1.86 & 1.86 & 1.86 \\
 & NT   & 0.057 & 0.057 & 0.057 & 0.057 & 0.058 & 0.058 \\
\hline
\end{tabular}
\end{table}

\begin{table}[!htbp]
\centering
\caption{Fixed true decoder, with $q=0$ for training and validation.
Loss and $R_L^2$ are means $\pm$ sample standard deviations over three seeds;
other entries are means. Loss, FE and NT use the validation data;
$R_L^2$ and merging use the original-distribution test data.
For C, FE and NT are diagnostics. Small standard deviations may
round to zero. A dash indicates that merging is not evaluated for A.}
\label{tab:exp6_cons}
\medskip
\small
\setlength{\tabcolsep}{4pt}
\begin{tabular}{cl|ccc|cc|cc|c}
\hline
$\kappa$ & Model & Loss & FE & NT & $E_{\mathrm{diag}}$ & $E_{\mathrm{off}}$ & \shortstack{$R_L^2$\\alone} & \shortstack{$R_L^2$\\together} & Merged \\
\hline
1 & A & $1.96\pm0.01$ & 1.90 & 0.057 & 0.00 & 0.00 & $0.96\pm0.01$ & $0.97\pm0.01$ & -- \\
 & B & $1.95\pm0.01$ & 1.89 & 0.057 & 0.02 & 0.04 & $0.97\pm0.01$ & $0.95\pm0.02$ & 0/3 \\
 & C & $4.39\pm0.02$ & 4.33 & 0.056 & 0.08 & 0.01 & $0.93\pm0.02$ & $0.93\pm0.01$ & 0/3 \\
\hline
2 & A & $2.01\pm0.03$ & 1.95 & 0.058 & 0.00 & 0.00 & $0.92\pm0.02$ & $0.93\pm0.02$ & -- \\
 & B & $1.94\pm0.00$ & 1.88 & 0.057 & 0.01 & 0.96 & $0.96\pm0.01$ & $0.42\pm0.15$ & 0/3 \\
 & C & $4.40\pm0.02$ & 4.34 & 0.056 & 0.16 & 0.12 & $0.87\pm0.03$ & $0.80\pm0.05$ & 0/3 \\
\hline
3 & A & $2.11\pm0.07$ & 2.05 & 0.059 & 0.00 & 0.00 & $0.83\pm0.05$ & $0.86\pm0.05$ & -- \\
 & B & $1.93\pm0.00$ & 1.87 & 0.057 & 0.01 & 1.36 & $0.96\pm0.01$ & $0.14\pm0.18$ & 0/3 \\
 & C & $4.42\pm0.03$ & 4.36 & 0.056 & 0.73 & 0.66 & $0.02\pm0.00$ & $0.02\pm0.03$ & 3/3 \\
\hline
5 & A & $2.46\pm0.20$ & 2.40 & 0.062 & 0.00 & 0.00 & $0.55\pm0.13$ & $0.62\pm0.12$ & -- \\
 & B & $1.92\pm0.00$ & 1.86 & 0.057 & 0.01 & 1.62 & $0.96\pm0.01$ & $-0.05\pm0.19$ & 0/3 \\
 & C & $4.34\pm0.02$ & 4.28 & 0.056 & 0.87 & 0.76 & $0.00\pm0.00$ & $-0.01\pm0.03$ & 3/3 \\
\hline
10 & A & $4.14\pm0.78$ & 4.06 & 0.077 & 0.00 & 0.00 & $-0.76\pm0.53$ & $-0.51\pm0.48$ & -- \\
 & B & $1.92\pm0.00$ & 1.86 & 0.058 & 0.01 & 1.73 & $0.96\pm0.01$ & $-0.14\pm0.16$ & 0/3 \\
 & C & $4.30\pm0.02$ & 4.24 & 0.056 & 0.90 & 0.78 & $0.00\pm0.00$ & $-0.02\pm0.02$ & 3/3 \\
\hline
20 & A & $10.87\pm3.07$ & 10.73 & 0.134 & 0.00 & 0.00 & $-6.01\pm2.10$ & $-5.02\pm1.91$ & -- \\
 & B & $1.92\pm0.00$ & 1.86 & 0.058 & 0.01 & 1.77 & $0.96\pm0.01$ & $-0.17\pm0.14$ & 0/3 \\
 & C & $4.29\pm0.02$ & 4.23 & 0.056 & 0.90 & 0.79 & $0.00\pm0.00$ & $-0.02\pm0.02$ & 3/3 \\
\hline
\end{tabular}
\end{table}

\begin{table}[!htbp]
\centering
\caption{Fixed true decoder, with the original training and validation distribution.
Notation and evaluation as in Table~\ref{tab:exp6_cons}.}
\label{tab:exp6_cons_paper}
\medskip
\small
\setlength{\tabcolsep}{4pt}
\begin{tabular}{cl|ccc|cc|cc|c}
\hline
$\kappa$ & Model & Loss & FE & NT & $E_{\mathrm{diag}}$ & $E_{\mathrm{off}}$ & \shortstack{$R_L^2$\\alone} & \shortstack{$R_L^2$\\together} & Merged \\
\hline
1 & A & $1.94\pm0.01$ & 1.88 & 0.057 & 0.00 & 0.00 & $0.97\pm0.01$ & $0.97\pm0.01$ & -- \\
 & B & $1.93\pm0.01$ & 1.87 & 0.057 & 0.01 & 0.01 & $0.97\pm0.01$ & $0.97\pm0.01$ & 0/3 \\
 & C & $4.36\pm0.02$ & 4.30 & 0.056 & 0.08 & 0.01 & $0.93\pm0.02$ & $0.93\pm0.01$ & 0/3 \\
\hline
2 & A & $1.98\pm0.02$ & 1.92 & 0.058 & 0.00 & 0.00 & $0.92\pm0.02$ & $0.92\pm0.01$ & -- \\
 & B & $1.93\pm0.01$ & 1.87 & 0.057 & 0.02 & 0.31 & $0.96\pm0.00$ & $0.78\pm0.08$ & 0/3 \\
 & C & $4.36\pm0.02$ & 4.30 & 0.056 & 0.16 & 0.12 & $0.87\pm0.03$ & $0.80\pm0.04$ & 0/3 \\
\hline
3 & A & $2.08\pm0.05$ & 2.02 & 0.059 & 0.00 & 0.00 & $0.84\pm0.05$ & $0.84\pm0.03$ & -- \\
 & B & $1.93\pm0.01$ & 1.88 & 0.057 & 0.03 & 0.66 & $0.95\pm0.00$ & $0.54\pm0.14$ & 0/3 \\
 & C & $4.39\pm0.02$ & 4.33 & 0.056 & 0.72 & 0.66 & $0.03\pm0.01$ & $0.02\pm0.03$ & 3/3 \\
\hline
5 & A & $2.42\pm0.17$ & 2.36 & 0.062 & 0.00 & 0.00 & $0.56\pm0.13$ & $0.56\pm0.07$ & -- \\
 & B & $1.94\pm0.01$ & 1.88 & 0.058 & 0.04 & 1.05 & $0.95\pm0.00$ & $0.27\pm0.19$ & 0/3 \\
 & C & $4.31\pm0.02$ & 4.25 & 0.056 & 0.88 & 0.76 & $0.00\pm0.00$ & $-0.01\pm0.00$ & 3/3 \\
\hline
10 & A & $4.04\pm0.69$ & 3.96 & 0.075 & 0.00 & 0.00 & $-0.73\pm0.51$ & $-0.74\pm0.28$ & -- \\
 & B & $1.94\pm0.01$ & 1.89 & 0.057 & 0.05 & 1.32 & $0.95\pm0.00$ & $0.08\pm0.18$ & 0/3 \\
 & C & $4.27\pm0.02$ & 4.21 & 0.056 & 0.90 & 0.78 & $0.00\pm0.00$ & $-0.01\pm0.00$ & 3/3 \\
\hline
20 & A & $10.53\pm2.78$ & 10.37 & 0.128 & 0.00 & 0.00 & $-5.88\pm2.05$ & $-5.91\pm1.13$ & -- \\
 & B & $1.94\pm0.01$ & 1.89 & 0.057 & 0.05 & 1.40 & $0.95\pm0.00$ & $0.01\pm0.16$ & 0/3 \\
 & C & $4.26\pm0.01$ & 4.20 & 0.056 & 0.91 & 0.79 & $0.00\pm0.00$ & $-0.01\pm0.00$ & 3/3 \\
\hline
\end{tabular}
\end{table}

\end{document}